\documentclass{lovartreport}
\usepackage{sansmath}

\title{SemWM: Data-Efficient Streaming World Models\\with Semantic Action Priors}
\author{Yuyao Li\textsuperscript{1,*,\ddag},\quad
  Ziyang Zhang\textsuperscript{2,*,\ddag},\quad
  Yubin Jing\textsuperscript{3,*},\quad
  Haofan Wang\textsuperscript{4},\quad
  Yichen Gong\textsuperscript{4,\dag}}
\reportbrand{Lovart}{Research}
\reporttype{TECHNICAL REPORT}
\reportnumber{01}
\reportversion{}
\reportshorttitle{SemWM: Data-Efficient Streaming World Models with Semantic Action Priors}
\reportauthorlayout{wide}
\reportauthornote{%
  \textsuperscript{1}Tsinghua University\quad
  \textsuperscript{2}Peking University\quad
  \textsuperscript{3}Georgia Institute of Technology\quad
  \textsuperscript{4}Lovart AI}
\reportabstractstyle{flat}
\reportmascot{}
\reportpartners{%
  \hfill
  \partnerwordmark[trim=228bp 142bp 275bp 151bp,clip]{27mm}{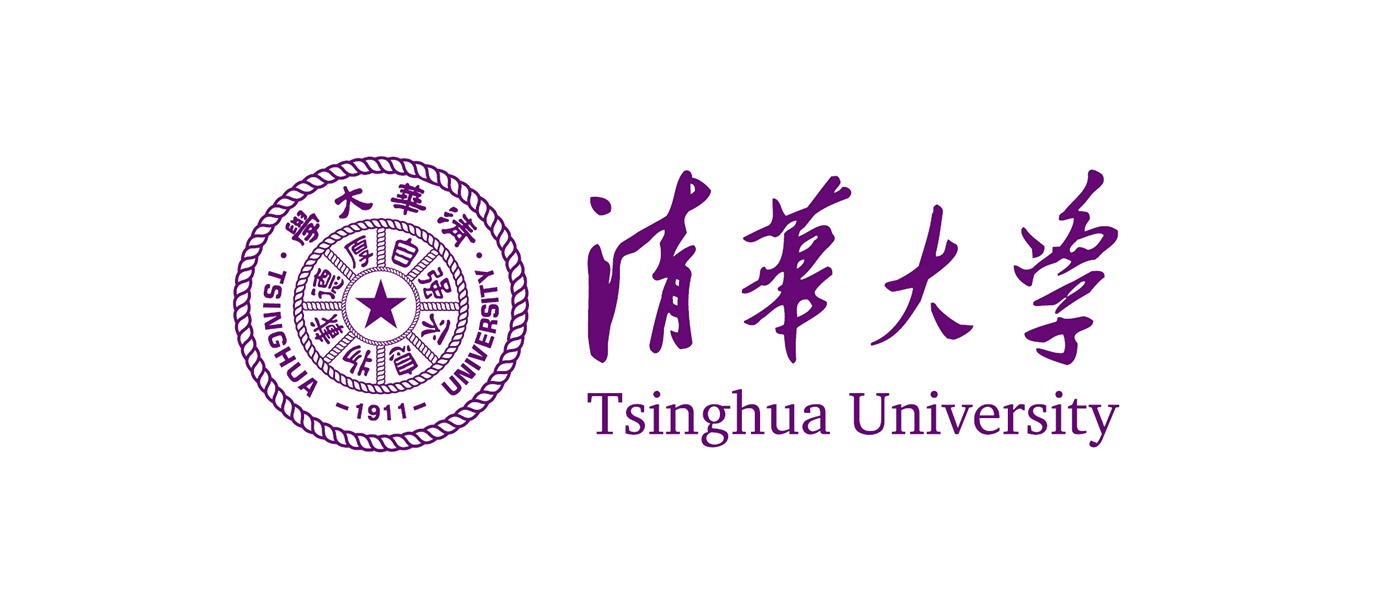}\hfill
  \partnerwordmark{28mm}{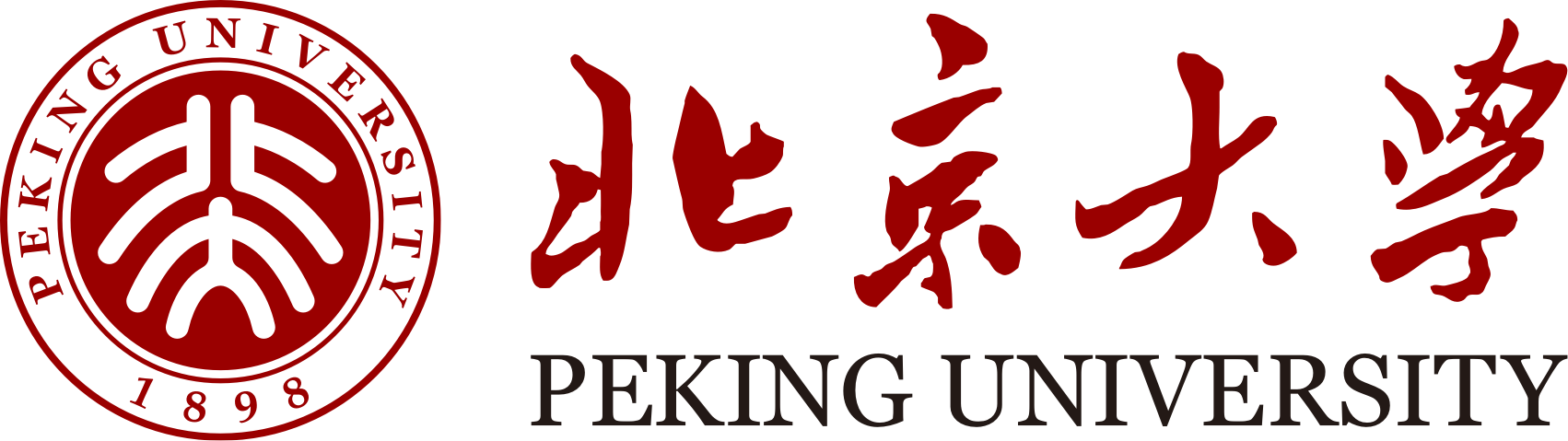}\hfill
  \partnerwordmark[trim=21bp 8bp 21bp 8bp,clip]{31mm}{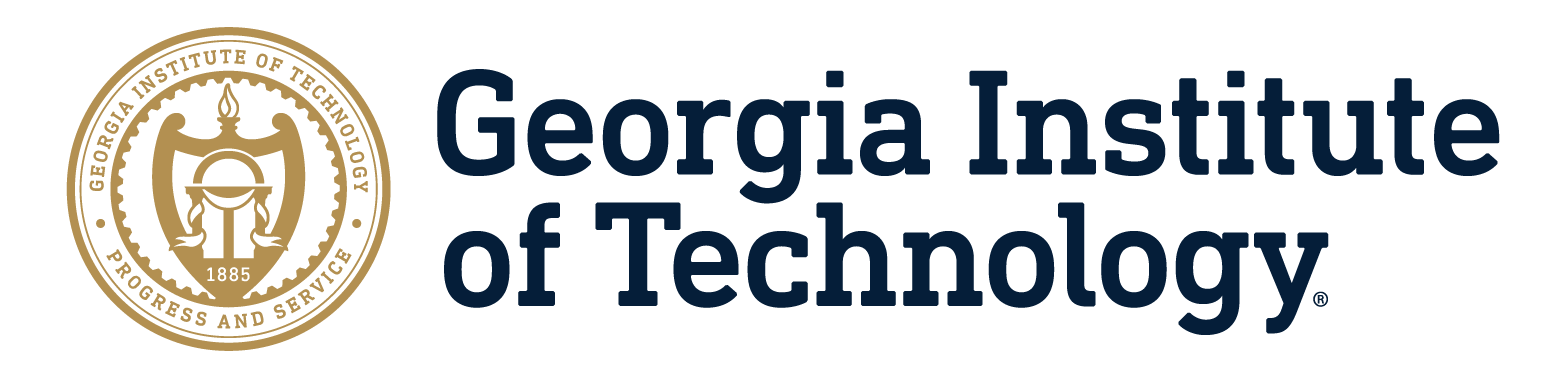}}
\date{November 2026}
\reportlinks{\href{https://www.lovart.ai}{lovart.ai}}
\hypersetup{pdftitle={SemWM: Data-Efficient Streaming World Models with Semantic Action Priors},
  pdfauthor={Yuyao Li, Ziyang Zhang, Yubin Jing, Haofan Wang, Yichen Gong}}

\begin{document}
\maketitle
\begingroup
\renewcommand\thefootnote{}%
\footnote{\textsuperscript{\ddag}Equal contribution.\quad \textsuperscript{*}Work done during an internship at Lovart AI.\quad \textsuperscript{\dag}Corresponding author.}%
\addtocounter{footnote}{-1}%
\endgroup

\begin{abstract}
Building interactive streaming world models typically requires large-scale action-labeled data and dedicated control branches trained from scratch.
Meanwhile, converting an offline model to a few-step streaming generator under lightweight fine-tuning easily degrades model performance.
We present \textbf{SemWM}, which builds first-person and third-person four-step streaming world models on the frozen MiniMax-H3 backbone with roughly 10K labeled clips each.
To better use the pretrained text-following prior, we initialize a learnable semantic action bank from motion-descriptive sentences and optimize it jointly with attention LoRA during offline training.
We introduce full-clip block-wise causal attention, a sliding-window KV cache, and a first-chunk attention sink in stages to prevent simultaneous changes in causal direction and history truncation from degrading control.
We then apply online causal consistency distillation and autoregressive distribution matching distillation to obtain a four-step streaming generator.
Action-control and VBench evaluations on held-out test sets show that both models achieve reliable action following, smooth switching, and consistent visual quality at four denoising steps.
Ablations confirm that semantic initialization and joint updates are essential for data-efficient control.
Under the same training budget, staged streaming adaptation outperforms direct sliding-window training on both interactive control and visual quality.
These results suggest that language-guided action conditioning and staged streaming adaptation can effectively turn pretrained video models into streaming world models under low data and parameter budgets.
Project page, code, and model weights are available at \url{https://liyuyao1216.github.io/SemWM/}.
\end{abstract}

\vspace{-2pt}
\noindent\begin{minipage}{\linewidth}
  \centering
  \resizebox{0.90\linewidth}{!}{\begin{sansmath}%
\begin{tikzpicture}[
  x=1cm, y=1cm,
  font=\sffamily,
  /utils/exec={
    \definecolor{TBlue}{HTML}{2B6CB0}
    \definecolor{TBlueDark}{HTML}{1E4E8C}
    \definecolor{TBlueBg}{HTML}{EBF4FF}
    \definecolor{TOrange}{HTML}{C87A3B}
    \definecolor{TOrangeDark}{HTML}{96521C}
    \definecolor{TOrangeBg}{HTML}{FDF6EE}
    \definecolor{TSlate}{HTML}{6B7280}
    \definecolor{TSlateBorder}{HTML}{D1D5DB}
    \definecolor{TSlateBg}{HTML}{F5F6F8}
    \definecolor{TInk}{HTML}{1F2937}
  },
  framebox/.style={inner sep=0pt, outer sep=0pt},
  keycapblue/.style={draw=TBlue, fill=TBlueBg, rounded corners=0.65mm, line width=0.55pt,
    minimum width=4.6mm, minimum height=3.6mm, inner xsep=2.0pt, inner ysep=0.2pt,
    font=\sffamily\fontsize{6.0}{6.4}\selectfont\bfseries, text=TBlueDark},
  keycaporg/.style={draw=TOrange, fill=TOrangeBg, rounded corners=0.65mm, line width=0.55pt,
    minimum width=4.6mm, minimum height=3.6mm, inner xsep=2.0pt, inner ysep=0.2pt,
    font=\sffamily\fontsize{6.0}{6.4}\selectfont\bfseries, text=TOrangeDark},
  keycapidle/.style={draw=TSlate!90, fill=TSlateBg, rounded corners=0.65mm, line width=0.5pt,
    minimum width=5.6mm, minimum height=3.6mm, inner xsep=2.0pt, inner ysep=0.2pt,
    font=\sffamily\fontsize{5.9}{6.4}\selectfont\bfseries, text=TSlate},
  tsbadge/.style={fill=TInk, fill opacity=0.72, text opacity=1, rounded corners=0.6mm,
    inner xsep=2.0pt, inner ysep=0.8pt, font=\sffamily\fontsize{5.4}{5.8}\selectfont\bfseries, text=white}
]

\fill[TBlue, rounded corners=1.3mm] (0.0, 4.60) rectangle (0.44, 8.56);
\node[rotate=90, font=\sffamily\fontsize{7.2}{7.8}\selectfont\bfseries, text=white]
  at (0.22, 6.58) {First-Person Control};

\foreach \i/\cx in {0/1.850, 1/4.542, 2/7.234, 3/9.926, 4/12.618, 5/15.310} {
  \node[framebox] (fp1\i) at (\cx, 7.83) {\includegraphics[width=2.54cm,height=1.46cm]{figures/teaser/fp1_\i.jpg}};
  \ifnum\i=0
    \draw[TBlue, line width=0.9pt] (fp1\i.south west) rectangle (fp1\i.north east);
    \node[tsbadge, fill=TBlue, fill opacity=0.92, anchor=north west] at ([xshift=0.9mm,yshift=-0.9mm]fp1\i.north west) {Input $I_0$};
  \else
    \draw[TSlateBorder, line width=0.45pt] (fp1\i.south west) rectangle (fp1\i.north east);
    \ifnum\i=5
      \node[tsbadge, anchor=north east] at ([xshift=-0.9mm,yshift=-0.9mm]fp1\i.north east) {15.6\,s};
    \fi
  \fi
}
\foreach \xs/\xe in {1.850/4.542, 4.542/7.234, 7.234/9.926, 9.926/12.618, 12.618/15.310} {
  \draw[-{Stealth[length=1.1mm,width=0.85mm]}, line width=0.55pt, TSlate!65] (\xs, 6.77) -- (\xe-0.06, 6.77);
}
\foreach \cx in {1.850, 4.542, 7.234, 9.926, 12.618, 15.310} {
  \draw[line width=0.45pt, TSlate!65] (\cx, 7.10) -- (\cx, 6.77);
  \fill[TBlue] (\cx, 6.77) circle (0.042);
}
\node[fill=white, inner xsep=1.8pt, inner ysep=0.4pt] at (3.196, 6.77) {%
  \tikz[baseline=(k.base)]{\node[keycapblue](k){A};}};
\node[fill=white, inner xsep=1.8pt, inner ysep=0.4pt] at (5.888, 6.77) {%
  \tikz[baseline=(k.base)]{\node[keycapblue](k){W+L};}};
\node[fill=white, inner xsep=1.8pt, inner ysep=0.4pt] at (8.580, 6.77) {%
  \tikz[baseline=(k.base)]{\node[keycapblue](k){I};}};
\node[fill=white, inner xsep=1.8pt, inner ysep=0.4pt] at (11.272, 6.77) {%
  \tikz[baseline=(k.base)]{\node[keycapblue](k){D};}};
\node[fill=white, inner xsep=1.8pt, inner ysep=0.4pt] at (13.964, 6.77) {%
  \tikz[baseline=(k.base)]{\node[keycapblue](k){W};}};

\foreach \i/\cx in {0/1.850, 1/4.542, 2/7.234, 3/9.926, 4/12.618, 5/15.310} {
  \node[framebox] (fp2\i) at (\cx, 5.66) {\includegraphics[width=2.54cm,height=1.46cm]{figures/teaser/fp2_\i.jpg}};
  \ifnum\i=0
    \draw[TBlue, line width=0.9pt] (fp2\i.south west) rectangle (fp2\i.north east);
    \node[tsbadge, fill=TBlue, fill opacity=0.92, anchor=north west] at ([xshift=0.9mm,yshift=-0.9mm]fp2\i.north west) {Input $I_0$};
  \else
    \draw[TSlateBorder, line width=0.45pt] (fp2\i.south west) rectangle (fp2\i.north east);
    \ifnum\i=5
      \node[tsbadge, anchor=north east] at ([xshift=-0.9mm,yshift=-0.9mm]fp2\i.north east) {15.6\,s};
    \fi
  \fi
}
\foreach \xs/\xe in {1.850/4.542, 4.542/7.234, 7.234/9.926, 9.926/12.618, 12.618/15.310} {
  \draw[-{Stealth[length=1.1mm,width=0.85mm]}, line width=0.55pt, TSlate!65] (\xs, 4.60) -- (\xe-0.06, 4.60);
}
\foreach \cx in {1.850, 4.542, 7.234, 9.926, 12.618, 15.310} {
  \draw[line width=0.45pt, TSlate!65] (\cx, 4.93) -- (\cx, 4.60);
  \fill[TBlue] (\cx, 4.60) circle (0.042);
}
\node[fill=white, inner xsep=1.8pt, inner ysep=0.4pt] at (3.196, 4.60) {%
  \tikz[baseline=(k.base)]{\node[keycapblue](k){A};}};
\node[fill=white, inner xsep=1.8pt, inner ysep=0.4pt] at (5.888, 4.60) {%
  \tikz[baseline=(k.base)]{\node[keycapblue](k){D};}};
\node[fill=white, inner xsep=1.8pt, inner ysep=0.4pt] at (8.580, 4.60) {%
  \tikz[baseline=(k.base)]{\node[keycapidle](k){Idle};}};
\node[fill=white, inner xsep=1.8pt, inner ysep=0.4pt] at (11.272, 4.60) {%
  \tikz[baseline=(k.base)]{\node[keycapblue](k){W};}};
\node[fill=white, inner xsep=1.8pt, inner ysep=0.4pt] at (13.964, 4.60) {%
  \tikz[baseline=(k.base)]{\node[keycapidle](k){Idle};}};

\draw[TSlateBorder, line width=0.5pt, densely dashed] (0.0, 4.31) -- (16.58, 4.31);

\fill[TOrange, rounded corners=1.3mm] (0.0, 0.12) rectangle (0.44, 4.08);
\node[rotate=90, font=\sffamily\fontsize{7.2}{7.8}\selectfont\bfseries, text=white]
  at (0.22, 2.10) {Third-Person Control};

\foreach \i/\cx in {0/1.850, 1/4.542, 2/7.234, 3/9.926, 4/12.618, 5/15.310} {
  \node[framebox] (tp1\i) at (\cx, 3.35) {\includegraphics[width=2.54cm,height=1.46cm]{figures/teaser/tp1_\i.jpg}};
  \ifnum\i=0
    \draw[TOrange, line width=0.9pt] (tp1\i.south west) rectangle (tp1\i.north east);
    \node[tsbadge, fill=TOrange, fill opacity=0.92, anchor=north west] at ([xshift=0.9mm,yshift=-0.9mm]tp1\i.north west) {Input $I_0$};
  \else
    \draw[TSlateBorder, line width=0.45pt] (tp1\i.south west) rectangle (tp1\i.north east);
    \ifnum\i=5
      \node[tsbadge, anchor=north east] at ([xshift=-0.9mm,yshift=-0.9mm]tp1\i.north east) {15.6\,s};
    \fi
  \fi
}
\foreach \xs/\xe in {1.850/4.542, 4.542/7.234, 7.234/9.926, 9.926/12.618, 12.618/15.310} {
  \draw[-{Stealth[length=1.1mm,width=0.85mm]}, line width=0.55pt, TSlate!65] (\xs, 2.29) -- (\xe-0.06, 2.29);
}
\foreach \cx in {1.850, 4.542, 7.234, 9.926, 12.618, 15.310} {
  \draw[line width=0.45pt, TSlate!65] (\cx, 2.62) -- (\cx, 2.29);
  \fill[TOrange] (\cx, 2.29) circle (0.042);
}
\node[fill=white, inner xsep=1.8pt, inner ysep=0.4pt] at (3.196, 2.29) {%
  \tikz[baseline=(k.base)]{\node[keycaporg](k){L};}};
\node[fill=white, inner xsep=1.8pt, inner ysep=0.4pt] at (5.888, 2.29) {%
  \tikz[baseline=(k.base)]{\node[keycaporg](k){L};}};
\node[fill=white, inner xsep=1.8pt, inner ysep=0.4pt] at (8.580, 2.29) {%
  \tikz[baseline=(k.base)]{\node[keycaporg](k){W+A};}};
\node[fill=white, inner xsep=1.8pt, inner ysep=0.4pt] at (11.272, 2.29) {%
  \tikz[baseline=(k.base)]{\node[keycaporg](k){K+L};}};
\node[fill=white, inner xsep=1.8pt, inner ysep=0.4pt] at (13.964, 2.29) {%
  \tikz[baseline=(k.base)]{\node[keycaporg](k){S};}};

\foreach \i/\cx in {0/1.850, 1/4.542, 2/7.234, 3/9.926, 4/12.618, 5/15.310} {
  \node[framebox] (tp2\i) at (\cx, 1.18) {\includegraphics[width=2.54cm,height=1.46cm]{figures/teaser/tp2_\i.jpg}};
  \ifnum\i=0
    \draw[TOrange, line width=0.9pt] (tp2\i.south west) rectangle (tp2\i.north east);
    \node[tsbadge, fill=TOrange, fill opacity=0.92, anchor=north west] at ([xshift=0.9mm,yshift=-0.9mm]tp2\i.north west) {Input $I_0$};
  \else
    \draw[TSlateBorder, line width=0.45pt] (tp2\i.south west) rectangle (tp2\i.north east);
    \ifnum\i=5
      \node[tsbadge, anchor=north east] at ([xshift=-0.9mm,yshift=-0.9mm]tp2\i.north east) {15.6\,s};
    \fi
  \fi
}
\foreach \xs/\xe in {1.850/4.542, 4.542/7.234, 7.234/9.926, 9.926/12.618, 12.618/15.310} {
  \draw[-{Stealth[length=1.1mm,width=0.85mm]}, line width=0.55pt, TSlate!65] (\xs, 0.12) -- (\xe-0.06, 0.12);
}
\foreach \cx in {1.850, 4.542, 7.234, 9.926, 12.618, 15.310} {
  \draw[line width=0.45pt, TSlate!65] (\cx, 0.45) -- (\cx, 0.12);
  \fill[TOrange] (\cx, 0.12) circle (0.042);
}
\node[fill=white, inner xsep=1.8pt, inner ysep=0.4pt] at (3.196, 0.12) {%
  \tikz[baseline=(k.base)]{\node[keycaporg](k){W};}};
\node[fill=white, inner xsep=1.8pt, inner ysep=0.4pt] at (5.888, 0.12) {%
  \tikz[baseline=(k.base)]{\node[keycaporg](k){W+D$|$L};}};
\node[fill=white, inner xsep=1.8pt, inner ysep=0.4pt] at (8.580, 0.12) {%
  \tikz[baseline=(k.base)]{\node[keycaporg](k){I+J};}};
\node[fill=white, inner xsep=1.8pt, inner ysep=0.4pt] at (11.272, 0.12) {%
  \tikz[baseline=(k.base)]{\node[keycaporg](k){W+A};}};
\node[fill=white, inner xsep=1.8pt, inner ysep=0.4pt] at (13.964, 0.12) {%
  \tikz[baseline=(k.base)]{\node[keycapidle](k){Idle};}};

\end{tikzpicture}%
\end{sansmath}%
}\\[-4pt]
  \captionsetup{aboveskip=4pt,belowskip=0pt}
  
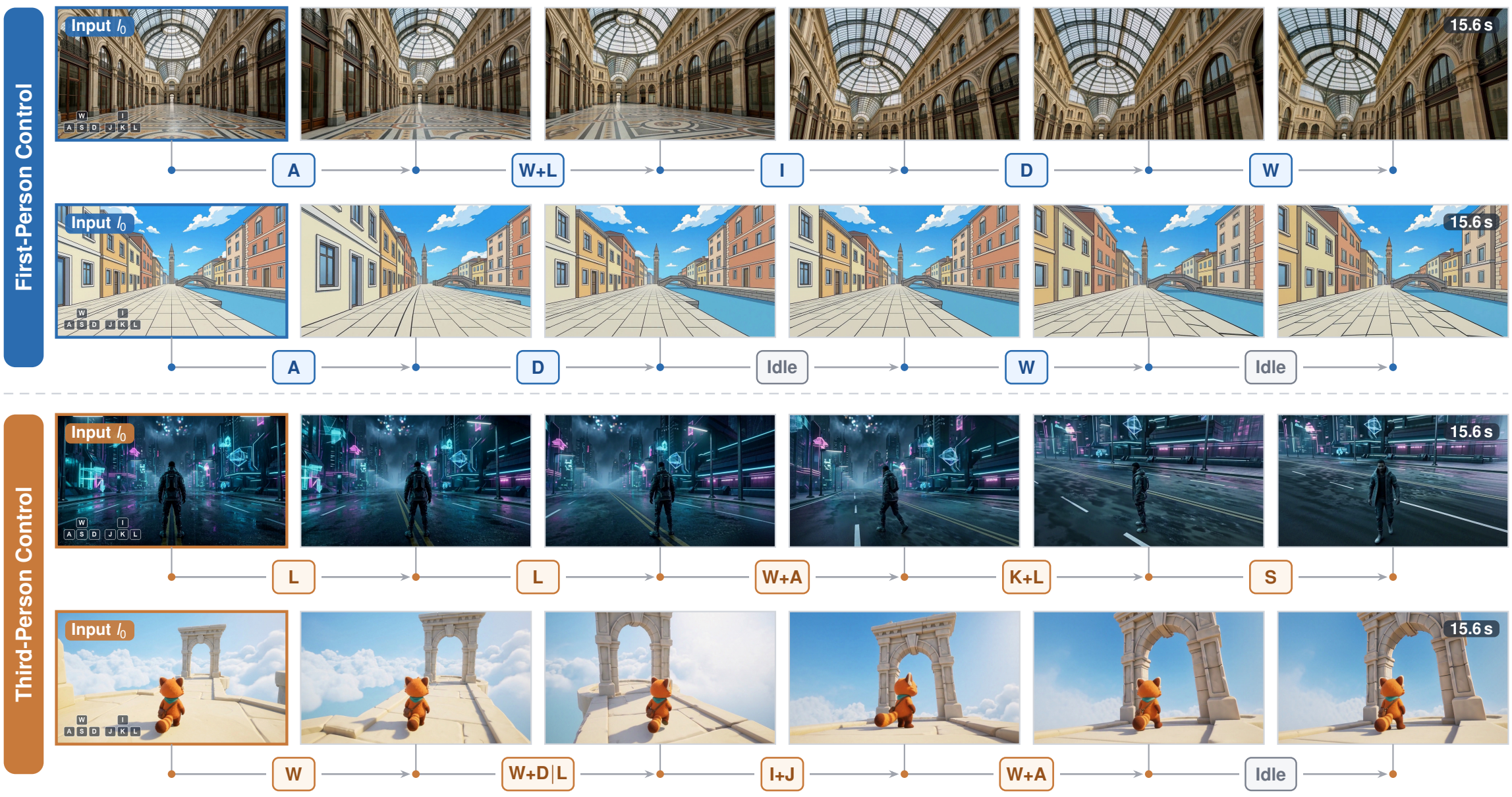
\captionof{figure}{Interactive four-step streaming rollouts generated by \textbf{SemWM} from a single initial image $I_0$. \textbf{Top:} first-person control across diverse initial images with composite movement, camera turns, and release stops. \textbf{Bottom:} third-person control across diverse initial images and visual styles.}
  \label{fig:teaser}
\end{minipage}
\clearpage

\section{Introduction}
\label{sec:intro}

Interactive video world models must respond continuously to user inputs during generation. When a user presses a key, changes direction, or releases a control mid-rollout, subsequent video chunks need to preserve spatiotemporal continuity while altering or halting motion at the right moment. Recent interactive world models such as Matrix-Game~2.0, WorldPlay, LingBot-World, and SolarWM support real-time keyboard or continuous camera-pose control~\citep{he2025matrixgame2,sun2025worldplay,lingbot2026world1,gao2026lingbotworld2,solarwm2026}. While these systems enable responsive interactive control, they rely on hundreds of thousands to millions of annotated clips, heavy cluster compute, and often dedicated control branches trained from scratch. To lower the data barrier for action learning, Yume~1.5 and H3-World reuse the text-conditioning pathway of pretrained video backbones, but are still limited to fixed text descriptions or offline bidirectional generation~\citep{mao2025yume15,h3world2026}. How to effectively use the pretrained text-following capability of a video foundation model and turn it into accurate keyboard control under a lightweight data budget remains a practical open question.

Turning an offline bidirectional action-conditioned model into a real-time few-step streaming generator further requires bridging bidirectional-to-causal adaptation, bounded long-horizon context caching, and few-step autoregressive distillation. Prior streaming methods typically build a causal teacher, initialize a few-step student via online causal Consistency Distillation (CD), and refine it with autoregressive Distribution Matching Distillation (DMD)~\citep{huang2025selfforcing,zhu2026causalforcing,zhao2026causalforcingpp}. For long-horizon inference, sliding-window KV caches paired with attention sinks further bound memory cost and suppress visual drift~\citep{yang2025longlive,liu2025rollingforcing}. Under lightweight LoRA adaptation, however, imposing block-wise causal masking together with a bounded sliding-window and attention-sink layout in a single transition easily disrupts the action-following behavior learned offline.

We present \textbf{SemWM}, a four-step interactive streaming world model built on MiniMax-H3. As shown in Figure~\ref{fig:teaser}, SemWM supports continuous multi-action rollouts across both first-person and third-person views. For action conditioning, rather than training a separate action encoder from scratch, we use the pretrained text-following capability of the video backbone directly as a semantic action prior. Each key is mapped to a natural-language sentence describing the corresponding visible motion, whose text embedding initializes a learnable semantic action bank. These semantic action conditions are temporally aligned to each video chunk and jointly optimized with the generator's attention LoRA during action adaptation. For the offline-to-streaming pipeline, we introduce causal and memory constraints in stages before distillation. Specifically, the offline action-conditioned teacher is first adapted to full-clip block-wise causal attention to learn unidirectional temporal dependencies on clean history. It then transitions to the bounded sliding-window KV cache with a first-chunk attention sink used at inference, preserving scene anchoring and action responsiveness under truncated context. From this streaming teacher, we initialize a few-step student with online causal CD and train the four-step generator via DMD on autoregressive self-rollouts.

Using this unified training pipeline, we train first-person and third-person four-step interactive video models with approximately 10K action-labeled clips, lightweight LoRA parameters, and compact staged training schedules. Ablation studies show that semantic action-sentence initialization substantially outperforms short action phrases and random vector initialization in action-following accuracy, while jointly updating the semantic action bank and staging the streaming adaptation each yield clear gains in controllability. Across multi-action control and VBench evaluations on held-out test sets, SemWM achieves accurate key following and responsive action switching at four denoising steps per chunk, while maintaining coherent visual continuity across diverse real-world and synthetic scenes.

Our main contributions are summarized as follows:
\begin{itemize}
  \item \textbf{Semantically Initialized Learnable Action Interface.} We introduce a learnable semantic action bank initialized from motion-descriptive sentences and jointly optimized with attention LoRA, and show clear controllability gains from both semantic initialization and joint bank updates.
  \item \textbf{Staged Offline-to-Streaming Adaptation Pipeline.} Within the causal-teacher, online causal CD, and autoregressive DMD framework, we introduce block-wise causal attention and bounded sliding-window caching with a first-chunk attention sink in separate stages before distillation, preserving action controllability during lightweight streaming conversion.
  \item \textbf{Data-Efficient Four-Step Streaming World Models.} We apply this pipeline to MiniMax-H3 to train first-person and third-person four-step interactive models. Both models achieve reliable action following and visual continuity across multi-action control and VBench evaluations on held-out test sets.
\end{itemize}

\section{Related Work}
\label{sec:related-work}

\subsection{Action-Conditioned Interactive World Models}
\label{sec:rw-action}

Early interactive video world models primarily target single-game environments, using action-conditioned diffusion or autoregressive modeling to simulate visual dynamics under user inputs~\citep{valevski2024gamengen,guo2025mineworld,che2024gamegenx}. Subsequent open-domain systems expand interactivity and scene coverage through added control modules or geometric interfaces. The Matrix-Game series and Hunyuan-GameCraft train on large-scale gaming and simulation corpora, injecting keyboard-and-mouse signals via dedicated action-attention modules or continuous camera mappings~\citep{zhang2025matrixgame,he2025matrixgame2,wang2026matrixgame3,li2025gamecraft,tang2025gamecraft2}. Infinite-World and ABot-World further extend discrete action control to long-horizon real-world and third-person interaction through pose-free hierarchical memory and multi-source data pipelines~\citep{wu2026infiniteworld,jiang2026abot}. WorldPlay, LingBot-World, and SolarWM instead incorporate PRoPE or Pl\"ucker ray embeddings for continuous 6-DoF camera trajectory control~\citep{sun2025worldplay,lingbot2026world1,gao2026lingbotworld2,solarwm2026}. Although camera-pose interfaces provide richer degrees of freedom than discrete keys, training these added conditioning pathways generally requires tens of thousands to millions of annotated clips.

To lower data and parameter adaptation costs, another line of work directly reuses the text-conditioning pathway of pretrained video backbones. Yume~1.5 splits text inputs into event descriptions and precomputed action descriptions, using the text encoder to condition on keyboard-and-mouse controls~\citep{mao2025yume15}. H3-World builds on MiniMax-H3 by mapping discrete keys to structured textual action prompts with per-latent attention routing and LoRA, enabling action control in an offline bidirectional setting with several thousand annotated clips~\citep{h3world2026}. Unlike methods that rely on fixed textual prompts or offline bidirectional generation, SemWM parameterizes discrete keys as semantically initialized learnable action representations within the pretrained text pathway and extends this lightweight interface to real-time streaming interaction.

\subsection{Bidirectional-to-Causal Few-Step Video Distillation}
\label{sec:rw-streaming}

Converting bidirectional video diffusion models into streaming autoregressive generators builds on Diffusion Forcing, which assigns independent noise levels across frames for causal training~\citep{chen2024diffusionforcing}. SkyReels-V2 and MAGI-1 extend this paradigm to long-video generation and native chunk-wise autoregression, but still require multi-step iterative denoising that falls short of real-time latency requirements~\citep{chen2025skyreelsv2,sandai2025magi1}. To reduce sampling steps, CausVid initializes a causal student from ODE trajectories generated by a bidirectional teacher and applies Distribution Matching Distillation (DMD) for four-step streaming synthesis~\citep{yin2024causvid}. Self-Forcing mitigates the exposure bias between ground-truth history during training and model-generated history at inference by computing DMD gradients over autoregressive self-rollouts~\citep{huang2025selfforcing}, a strategy also adopted by Matrix-Game~2.0 for interactive world modeling~\citep{he2025matrixgame2}.

However, Causal Forcing shows that initializing a causal student directly from bidirectional teacher trajectories violates frame-level injectivity and causes initialization mismatch~\citep{zhu2026causalforcing}. Therefore, it trains an explicit block-wise causal teacher before causal ODE initialization and DMD. Subsequently, Causal Forcing++ replaces offline trajectory generation with online causal Consistency Distillation (CD) to reduce initialization cost~\citep{zhao2026causalforcingpp}, and ForgeWM extends online causal CD and autoregressive DMD to action-conditioned game world models~\citep{li2026forgewm}. SolarWM instead combines teacher forcing with AnyFlow initialization during causal adaptation to obtain a few-step initializer directly, followed by DMD-based causal training with KV cache gradients~\citep{solarwm2026}. In interactive settings, existing causal distillation pipelines still rely on large-scale causal training or dedicated action modules trained from scratch. Without adding separate action encoders, SemWM starts from a lightweight offline action-conditioned teacher and stages the bidirectional-to-causal transition before online causal CD and autoregressive DMD, preserving key-following accuracy in four-step streaming generation.

\subsection{Long-Horizon Streaming Context and Cache Management}
\label{sec:rw-memory}

During long-horizon streaming inference, retaining the full KV cache of all past frames causes memory and compute costs to grow linearly with generation length, whereas naive history truncation leads to visual appearance drift. One class of methods addresses this trade-off through history compression or explicit memory retrieval. FramePack and Yume~1.5 compress historical frames into a fixed context budget via temporal importance or spatiotemporal-channel compression~\citep{zhang2025framepack,mao2025yume15}. WorldPlay and Matrix-Game~3.0 instead maintain camera-aware geometric memory banks to retrieve relevant past frames upon viewpoint revisits~\citep{sun2025worldplay,wang2026matrixgame3}.

A lighter alternative uses a fixed-size sliding-window KV cache paired with an attention sink anchored on initial context to suppress long-horizon drift. LongLive and Rolling Forcing align training and inference cache layouts using short-window attention and a first-frame attention sink~\citep{yang2025longlive,liu2025rollingforcing}, and Reward Forcing updates sink representations with an exponential moving average (EMA-Sink) to mitigate visual stagnation~\citep{lu2025rewardforcing}. Without retraining, Commit Forcing restricts KV cache updates to the preceding block~\citep{jing2026commitforcing}. In terms of training stage, these training methods as well as Matrix-Game~2.0 typically narrow the cache window during autoregressive DMD or long-horizon streaming tuning~\citep{he2025matrixgame2}, whereas Causal Forcing++ and ForgeWM train their pre-distillation causal teachers on clean full-clip history~\citep{zhao2026causalforcingpp,li2026forgewm}. Explicit memory modules add architectural and retrieval overhead, whereas deferring window truncation until few-step distillation forces the model to adapt to truncated context and step reduction simultaneously, which can degrade action responsiveness under lightweight fine-tuning. SemWM instead uses a parameter-free sliding-window KV cache with a first-chunk attention sink and adapts the causal teacher to this bounded cache layout in a separate stage before distillation.

\section{Method}
\label{sec:method}

\begin{figure}[htbp]
  \centering
  \input{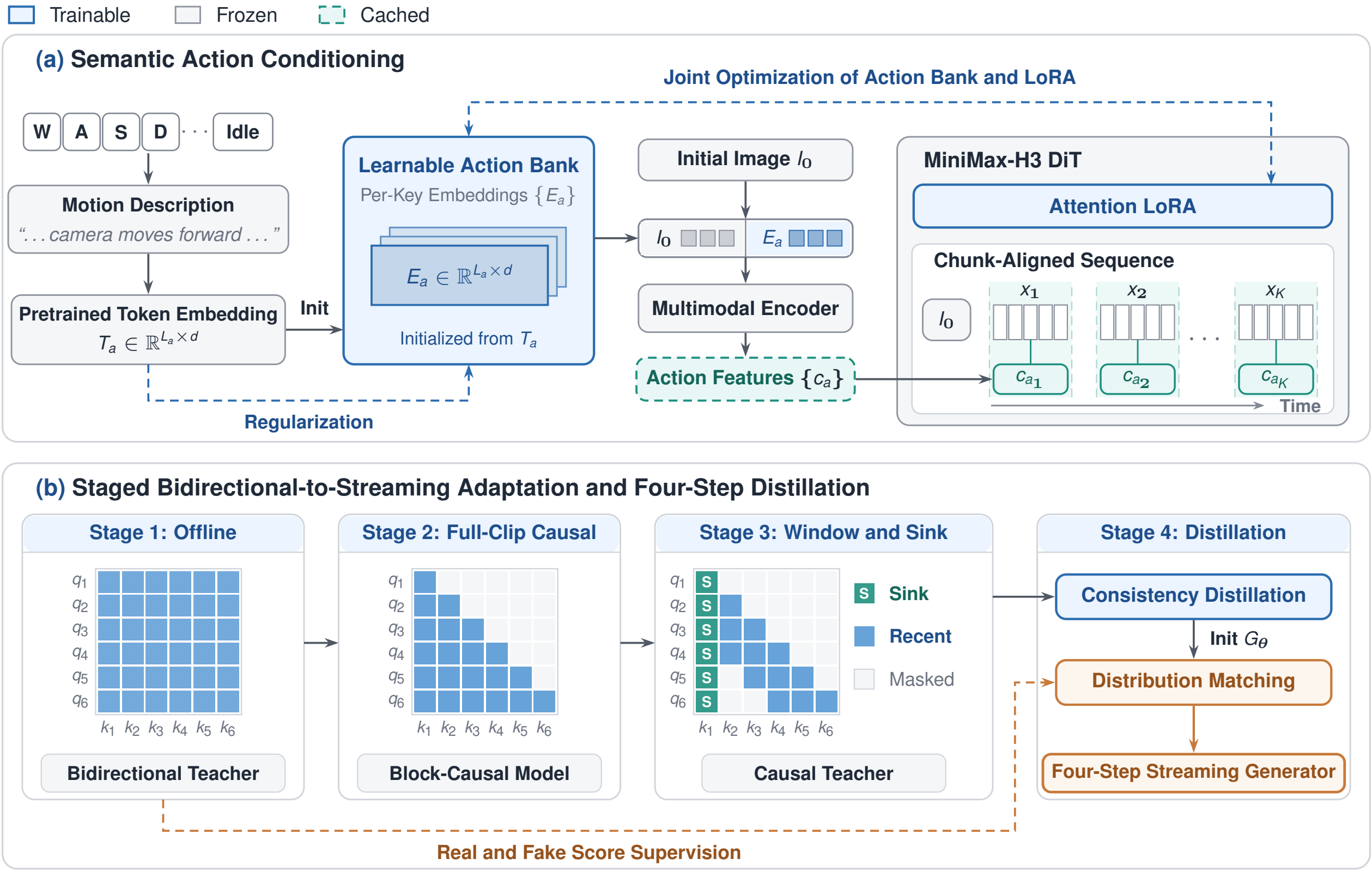}
  \caption{Overview of SemWM, which turns a pretrained video backbone into a four-step streaming world model. \textbf{(a)} Each discrete key initializes a learnable action bank from motion-descriptive token embeddings. The action bank is encoded with the initial image, aligned to video chunks, jointly updated with attention LoRA, and cached after offline training. \textbf{(b)} From the offline bidirectional teacher, we stage block-causal and sliding-window sink adaptation to build a causal teacher. We then apply consistency distillation to this causal teacher and distribution matching supervised by the bidirectional teacher to train the four-step generator.}
  \label{fig:overview}
\end{figure}

Figure~\ref{fig:overview} shows an overview of SemWM, which adapts the frozen pretrained video diffusion model MiniMax-H3~\citep{minimax2026h3} into a four-step interactive streaming world model. Given an initial image $I_0$ and chunk-by-chunk discrete key inputs, SemWM freezes the pretrained DiT, multimodal encoder, and 3D VAE across all stages, optimizing a lightweight semantic action bank and attention LoRA parameters~\citep{hu2022lora}. In the following subsections, we detail our semantic action conditioning, staged streaming adaptation, and few-step distillation.

\subsection{Semantic Action Conditioning}
\label{sec:method-bank}

Discrete keys are symbolic commands without inherent visual semantics, so learning action embeddings from random initialization typically requires substantial labeled data. Mapping each key to a motion-descriptive sentence reuses the pretrained language prior of the video backbone. However, general-purpose token embeddings are not tailored to fine-grained action control, and keeping them frozen limits how closely they fit the target motion dynamics. Therefore, we construct a learnable semantic action bank initialized from motion-descriptive sentences and jointly updated with the generator.

\paragraph{Bank Construction and Semantic Initialization.}
For the discrete key set $\mathcal{A}$ covering translations, rotations, composite keys, and the idle state, we write a natural-language sentence describing the corresponding visible motion for each key $a \in \mathcal{A}$, using perspective-specific motion vocabularies for first-person and third-person interaction. Each sentence is tokenized into $L_a$ tokens and looked up in the $d$-dimensional token embedding layer of the frozen multimodal encoder to obtain pretrained token embeddings $T_a \in \mathbb{R}^{L_a \times d}$. We then maintain a learnable action embedding $E_a \in \mathbb{R}^{L_a \times d}$ for each key $a \in \mathcal{A}$ and initialize $E_a$ from $T_a$. Because the action bank reproduces the pretrained sentence embeddings at initialization, the model can already distinguish motion directions at the start of training via the backbone's text-following capability.

\paragraph{Temporal Alignment and Joint Training.}
During the forward pass, the learnable action embedding $E_a$ and the initial image $I_0$ are fed into the frozen multimodal encoder to extract action conditioning features. MiniMax-H3 concatenates the first-frame condition, action conditioning features, and video latents into a shared sequence processed by single-stream self-attention; within these layers, the action conditioning features of each chunk are temporally aligned to the corresponding video latent interval so that each chunk attends to its matched key command. During offline adaptation, the model uses full bidirectional attention over complete video clips and jointly updates the action bank and DiT attention LoRA under the flow-matching objective~\citep{lipman2023flow}, yielding the \emph{bidirectional teacher}. We add a regularization term $\lambda \|E_a - T_a\|_F^2 / \|T_a\|_F^2$ to the training loss to keep $E_a$ close to $T_a$ and prevent overfitting on limited data. Once offline training finishes, we freeze the learned action bank and cache the encoded conditioning features for each key, avoiding repeated multimodal encoder passes during subsequent training and inference. Therefore, later streaming and distillation stages update only the attention LoRA.

\subsection{Staged Bidirectional-to-Streaming Adaptation}
\label{sec:method-streaming}

The bidirectional teacher attends to future frames when denoising each chunk and therefore cannot be used directly for online chunk-by-chunk interaction. Meanwhile, to bound memory cost and suppress visual drift during long-horizon streaming inference, we use a fixed-size sliding-window KV cache with an attention sink anchored on initial context rather than accumulating all past frames. Under lightweight LoRA adaptation, switching from full bidirectional attention directly to both block-wise causal masking and a truncated sliding window changes temporal directionality and context range simultaneously. Such an abrupt transition easily disrupts the key-following behavior learned offline. To avoid this, we split these two structural changes into two sequential teacher-forced flow-matching stages on clean history before few-step distillation.

\paragraph{Full-Clip Block-Wise Causal Adaptation.}
The first stage adapts the model solely from bidirectional attention to unidirectional temporal prediction. We partition each $K$-chunk training clip into chunks $\{x_1, \dots, x_K\}$ of $L_c = 5$ 3D-VAE video latents and feed clean ground-truth chunks alongside noisy target chunks under a block-wise causal attention mask. Within each chunk, the five video latents attend bidirectionally, whereas the $k$-th noisy chunk attends only to the first-frame condition, its aligned action condition, and all preceding clean chunks $x_{<k}$, with future chunks masked out. Because the full clip history is retained without truncation, the LoRA parameters first establish stable chunk-wise causal prediction under complete context.

\paragraph{Sliding-Window and First-Chunk Attention Sink Adaptation.}
The second stage narrows the historical context to the fixed cache window used at inference. After a brief local-window warmup without an attention sink, we switch to the attention mask combining a sliding window with a first-chunk attention sink. With a window capacity of $W = 3$ chunks, the $k$-th target chunk attends to all preceding chunks when $k \le W$. For $k > W$, its accessible historical chunk index set $\mathcal{H}(k)$ retains only the first video chunk as a first-chunk attention sink together with the $W - 1$ most recent chunks:
\begin{equation}
  \mathcal{H}(k) = \{1\} \cup \{k - W + 1, \dots, k - 1\}, \qquad k > W.
  \label{eq:window}
\end{equation}
Here, the first-frame condition and first-chunk attention sink preserve the appearance and geometry of the initial scene, while the two recent chunks maintain local motion continuity and key-switch transitions. After this pre-distillation stage, we obtain a \emph{causal teacher} that operates under the same cache layout as streaming inference.

\subsection{Few-Step Distillation and Streaming Inference}
\label{sec:method-distill}

The causal teacher obtained in Section~\ref{sec:method-streaming} still requires multi-step sampling and is trained only on clean ground-truth history. To reduce sampling to four steps per chunk and mitigate exposure bias at inference, we perform online causal consistency distillation followed by distribution matching distillation.

\paragraph{Online Causal Consistency Distillation.}
Using the causal teacher to initialize the frozen teacher, trainable student, and exponential moving average (EMA) network, we perform online causal consistency distillation~\citep{song2023consistency,zhao2026causalforcingpp}. Each iteration samples a clean ground-truth prefix paired with a single noisy target chunk, covering both initial chunks and key-switching chunks. On a discrete noise grid, the frozen teacher advances one denoising step from the current noise level, and the EMA network produces the target prediction. The student learns to match this target directly from the original noise level, with the consistency loss averaged over video latents that carry valid action labels in the target chunk. This stage provides a stable initializer for four-step causal generation.

\paragraph{Distribution Matching Distillation.}
We initialize the four-step student generator $G_\theta$ from the consistency-distilled checkpoint and perform multi-chunk autoregressive self-rollouts under the sliding-window KV cache and first-chunk attention sink, conditioning subsequent chunks on model-generated history~\citep{huang2025selfforcing}. After re-noising the generated video latent sequence $\tilde{x}$ to $\tilde{x}_t$, we use the bidirectional teacher from Section~\ref{sec:method-bank} as the frozen real-score network $s_{\mathrm{real}}$ and initialize a trainable fake-score network $s_\phi$ from the same checkpoint~\citep{yin2024dmd,zhu2026causalforcing}. The distribution-matching gradient for the student generator is given by the difference between their predictions:
\begin{equation}
  \nabla_\theta \mathcal{L}_{\mathrm{DMD}} = \mathbb{E}_{t, \epsilon}\!\left[ \omega(t) \left( s_\phi(\tilde{x}_t, t, c) - s_{\mathrm{real}}(\tilde{x}_t, t, c) \right) \frac{\partial \tilde{x}}{\partial \theta} \right],
  \label{eq:dmd}
\end{equation}
where $\epsilon \sim \mathcal{N}(0, \mathbf{I})$ is standard Gaussian noise, $\omega(t)$ is a normalization weight, and $c$ denotes the first-frame condition together with chunk-aligned action conditions. The fake-score network $s_\phi$ is updated alternately on student-generated rollouts with the flow-matching loss. Because it retains full bidirectional attention, the bidirectional teacher provides global supervision for both action following and visual quality.

\paragraph{Streaming Inference.}
At inference time, the model encodes the initial image $I_0$ as the first-frame condition. For each new video chunk, it reads the current key state and retrieves the cached action conditioning features. It then performs four denoising steps conditioned on the first-frame condition, the first-chunk attention sink, and the KV cache of the two most recent chunks. Once the five video latents of the current chunk are decoded by the 3D VAE into 17 frames, corresponding to roughly 0.7 seconds at 24~FPS, its key-value states enter the sliding-window cache while older intermediate chunks are evicted. This allows continuous chunk-by-chunk generation beyond the training clip length while keeping memory footprint and per-chunk latency constant.

\section{Experiments}
\label{sec:experiments}

\subsection{Experimental Setup}
\label{sec:exp-setup}

\paragraph{Datasets.}
We construct two action-labeled video datasets for the first-person and third-person models, splitting each dataset into disjoint training and test sets by recording source. The first-person training set contains approximately 12K video clips. It combines gaming and real-world street videos from Sekai~\citep{li2025sekai} with 3D synthetic videos rendered in Blender along recorded camera trajectories. Its action space covers 13 discrete action states, including camera translation, view rotation, forward composite movements, and the idle state. The third-person training set contains approximately 10K video clips. It combines open-world gameplay recordings from ABot-World-Explorer~\citep{jiang2026abot} with synthetic videos generated from action prompts by a pretrained video model. Its action space covers 33 discrete action states, including character movement, camera rotation, common composite controls, and the idle state. Across both action spaces, \texttt{W/A/S/D} control camera translation or character movement, \texttt{I/J/K/L} control view or camera rotation, and \texttt{Idle} denotes the key-release idle state. All videos are sampled at $1280 \times 736$ resolution and 24~FPS. Under the native spatiotemporal compression ratio of the MiniMax-H3 3D VAE, each video chunk contains $L_c = 5$ video latents and decodes into 17 consecutive frames.

\paragraph{Training and Inference Details.}
Both models are trained on the frozen MiniMax-H3 backbone with a token embedding dimension of $d = 5120$. For the first-person model, each action embedding is parameterized as $E_a = Q_a V$ with rank $r = 192$, where $Q_a \in \mathbb{R}^{L_a \times r}$ denotes action-specific coefficients and $V \in \mathbb{R}^{r \times d}$ is a shared basis initialized by least-squares fitting to $T_a$. For the third-person model, each $E_a$ is updated directly as a full matrix initialized from $T_a$. Both models use a regularization weight of $\lambda = 0.01$ and rank-$32$ LoRA on the DiT attention projections. All stages are trained in BF16 mixed precision with AdamW, using a lower learning rate during few-step distillation to stabilize autoregressive distribution alignment. During DMD, we update the fake-score network five times per generator step to keep score estimation aligned with student rollouts. The sliding-window capacity is $W = 3$ chunks, comprising one first-chunk attention sink and two recent chunks. At inference, the model conditions on the initial image $I_0$ and runs four denoising steps per new video chunk. After each chunk is generated, the key-value states of its clean latents enter the sliding-window cache.

\paragraph{Evaluation Setup and Metrics.}
We evaluate interactive control accuracy and visual quality on the held-out test sets of both models. On the first-person test set, we replay recorded ground-truth key sequences from the initial frames to compute PSNR and 3D relative camera pose errors against the reference videos. In addition, we run scheduled single-action and multi-action switching sequences with fixed initial frames and random seeds. On these generated rollouts, we evaluate movement, rotation, and stopping on the first-person test set via camera pose estimation, evaluate character movement, camera rotation, and stopping on the third-person test set using camera pose and optical-flow estimators, and compute VBench~\citep{huang2024vbench} scores for subject consistency, background consistency, motion smoothness, imaging quality, and aesthetic quality. Additional multi-turn evaluations on the public WBench navigation subset~\citep{wbench2026} are reported in Appendix~\ref{sec:appendix-wbench}.

\subsection{Action Control and Visual Quality Comparisons}
\label{sec:exp-quant}

\paragraph{First-Person Comparison.}
To measure control accuracy and visual quality under identical initial frames and discrete key sequences, we evaluate both models on the held-out test sets, as summarized in Table~\ref{tab:testset}. On the first-person test set in Table~\ref{tab:testset}(a), we compare SemWM-FP against three representative baselines covering the unadapted offline MiniMax-H3 backbone~\citep{minimax2026h3}, the dedicated action-injection streaming model Matrix-Game 2.0~\citep{he2025matrixgame2}, and the text-conditioned streaming model Yume 1.5~\citep{mao2025yume15}. With only four streaming denoising steps, SemWM-FP improves over the 50-step offline MiniMax-H3 baseline conditioned on the same motion descriptions across multi-action control, trajectory replay, and most VBench metrics. Among the open-source interactive baselines, Matrix-Game 2.0 obtains slightly higher discrete control scores but shows larger rotation error and lower VBench scores. Yume 1.5 attains higher Imaging Quality, yet struggles with multi-action switching and key-release stopping while dropping to 19.62~dB PSNR. Overall, SemWM-FP achieves a balanced trade-off across interactive control, trajectory fidelity, and temporal consistency.

\paragraph{Third-Person Comparison.}
On the third-person test set in Table~\ref{tab:testset}(b), we compare SemWM-TP on fixed-length action sequences against the unadapted MiniMax-H3 backbone, the offline bidirectional model H3-World~\citep{h3world2026}, and the four-step streaming model ABot-World~\citep{jiang2026abot}. Compared with the world-model baselines, four-step streaming SemWM-TP reaches 95.75\% on character movement, 90.45\% on camera rotation, and 100.00\% on stopping, scoring higher than both offline H3-World and four-step streaming ABot-World across action control and all five VBench metrics. Meanwhile, its VBench scores at four streaming steps remain close to those of the 50-step offline MiniMax-H3 backbone, confirming that staged streaming adaptation and few-step distillation preserve the visual quality of the pretrained generator.

\begin{table}[!htbp]
\centering
\caption{\textbf{Control accuracy and VBench visual quality on the held-out test sets.} Each model is evaluated at its native released resolution. Best results in each column are in \textbf{bold} and second-best are \underline{underlined}. SC, BC, MS, IQ, and AQ denote Subject Consistency, Background Consistency, Motion Smoothness, Imaging Quality, and Aesthetic Quality.}
\label{tab:testset}
\footnotesize
\setlength{\tabcolsep}{3.0pt}
\begin{subtable}{\linewidth}
\centering
\subcaption{First-person test set.}
\label{tab:testset-fp}
\begin{tabular}{lcccccccccc}
\reporttoprule
 & & \multicolumn{2}{c}{\textbf{Multi-Action}} & \multicolumn{2}{c}{\textbf{GT Replay}} & \multicolumn{5}{c}{\textbf{VBench}} \\
\cmidrule(lr){3-4}\cmidrule(lr){5-6}\cmidrule(lr){7-11}
\rowcolor{LovartLight}
\textbf{Model} & \textbf{Res.} & \textbf{Acc. $\uparrow$} & \textbf{Switch / Stop $\uparrow$} & \textbf{PSNR $\uparrow$} & \textbf{RPE (m / $^\circ$) $\downarrow$} & \textbf{SC $\uparrow$} & \textbf{BC $\uparrow$} & \textbf{MS $\uparrow$} & \textbf{IQ $\uparrow$} & \textbf{AQ $\uparrow$} \\
\midrule
MiniMax-H3~\citep{minimax2026h3} & 736p & 76.43\% & 81.94\% / 70.83\% & \underline{26.59} & 0.642 / 4.68 & 89.83\% & \underline{93.60\%} & 98.87\% & \underline{57.96\%} & 51.63\% \\
Matrix-Game 2.0 (2025)~\citep{he2025matrixgame2} & 352p & \textbf{85.30\%} & \textbf{88.89\%} / \textbf{100.00\%} & 24.84 & 0.634 / 6.16 & 82.30\% & 90.16\% & 99.00\% & 52.80\% & 48.20\% \\
Yume 1.5 (2025)~\citep{mao2025yume15} & 704p & 59.58\% & 80.09\% / 10.42\% & 19.62 & \textbf{0.526} / \underline{4.42} & \underline{90.12\%} & 93.57\% & \underline{99.09\%} & \textbf{63.78\%} & \textbf{52.50\%} \\
\midrule
\reporthighlight
\textbf{SemWM-FP (Ours)} & 736p & \underline{84.17\%} & \underline{86.11\%} / \underline{92.36\%} & \textbf{28.19} & \underline{0.534} / \textbf{4.14} & \textbf{92.63\%} & \textbf{95.31\%} & \textbf{99.14\%} & 56.84\% & \underline{52.04\%} \\
\bottomrule
\end{tabular}
\end{subtable}

\vspace{6pt}

\begin{subtable}{\linewidth}
\centering
\subcaption{Third-person test set.}
\label{tab:testset-tp}
\begin{tabular}{lcccccccccc}
\reporttoprule
 & & & \multicolumn{3}{c}{\textbf{Action Control}} & \multicolumn{5}{c}{\textbf{VBench}} \\
\cmidrule(lr){4-6}\cmidrule(lr){7-11}
\rowcolor{LovartLight}
\textbf{Model} & \textbf{Mode} & \textbf{Res.} & \textbf{Char. Move $\uparrow$} & \textbf{Cam. Rot. $\uparrow$} & \textbf{Stop $\uparrow$} & \textbf{SC $\uparrow$} & \textbf{BC $\uparrow$} & \textbf{MS $\uparrow$} & \textbf{IQ $\uparrow$} & \textbf{AQ $\uparrow$} \\
\midrule
MiniMax-H3~\citep{minimax2026h3} & Offline Bidir. & 736p & 53.39\% & \underline{82.29\%} & 91.67\% & \underline{91.20\%} & \textbf{95.91\%} & \underline{98.82\%} & \textbf{71.22\%} & \underline{59.80\%} \\
H3-World (2026)~\citep{h3world2026} & Offline Bidir. & 480p & 34.90\% & 65.28\% & 34.03\% & 90.32\% & 94.60\% & 98.56\% & 65.66\% & 57.19\% \\
ABot-World (2026)~\citep{jiang2026abot} & 4-Step Stream. & 704p & \underline{75.17\%} & 75.00\% & \underline{93.06\%} & 84.55\% & 92.82\% & 97.96\% & 67.44\% & 57.16\% \\
\midrule
\reporthighlight
\textbf{SemWM-TP (Ours)} & \textbf{4-Step Stream.} & 736p & \textbf{95.75\%} & \textbf{90.45\%} & \textbf{100.00\%} & \textbf{92.82\%} & \underline{95.76\%} & \textbf{99.01\%} & \underline{68.44\%} & \textbf{59.96\%} \\
\bottomrule
\end{tabular}
\end{subtable}
\end{table}

\subsection{Human Evaluation}
\label{sec:exp-human}

To further evaluate interactive generation quality from a human perspective, we conduct a pairwise double-blind user study comparing SemWM-FP and SemWM-TP against representative baseline models under shared initial frames $I_0$ and key sequences. Model identities are hidden and both left-to-right video placement and question order are randomized, with evaluators judging each pair as win, tie, or loss on action control, visual quality, and overall preference. Table~\ref{tab:human-eval} summarizes the results. Across both first-person and third-person settings, SemWM achieves higher overall preference than all baseline models, combining responsive multi-stage key control with stable scene geometry and visual quality.

\begin{table}[htbp]
\centering
\caption{\textbf{Pairwise double-blind human evaluation (Win / Tie / Lose, \%).} Each cell reports the percentage of SemWM wins, ties, and losses under shared initial frames and key sequences.}
\label{tab:human-eval}
\footnotesize
\setlength{\tabcolsep}{7.0pt}
\begin{tabular}{lccc}
\reporttoprule
\rowcolor{LovartLight}
\textbf{Comparison} & \textbf{Action Control} & \textbf{Visual Quality} & \textbf{Overall Preference} \\
\midrule
SemWM-FP vs.\ MiniMax-H3~\citep{minimax2026h3} & 54.9 / 37.9 / 7.2 & 41.6 / 28.2 / 30.2 & \textbf{60.7} / 18.5 / 20.8 \\
SemWM-FP vs.\ Matrix-Game 2.0~\citep{he2025matrixgame2} & 52.1 / 46.5 / 1.4 & 91.5 / 4.7 / 3.8 & \textbf{97.4} / 1.2 / 1.4 \\
SemWM-FP vs.\ Matrix-Game 3.0~\citep{wang2026matrixgame3} & 35.7 / 61.4 / 2.9 & 62.2 / 25.8 / 12.0 & \textbf{78.5} / 15.1 / 6.4 \\
SemWM-FP vs.\ Yume 1.5~\citep{mao2025yume15} & 65.0 / 29.8 / 5.2 & 76.1 / 17.8 / 6.1 & \textbf{90.1} / 6.3 / 3.6 \\
\midrule
SemWM-TP vs.\ MiniMax-H3~\citep{minimax2026h3} & 53.1 / 28.3 / 18.6 & 33.0 / 54.0 / 13.0 & \textbf{62.3} / 16.6 / 21.1 \\
SemWM-TP vs.\ H3-World~\citep{h3world2026} & 83.2 / 14.0 / 2.8 & 78.1 / 19.1 / 2.8 & \textbf{99.2} / 0.3 / 0.5 \\
SemWM-TP vs.\ ABot-World~\citep{jiang2026abot} & 38.3 / 46.7 / 15.0 & 98.5 / 0.6 / 0.9 & \textbf{89.8} / 7.2 / 3.0 \\
\bottomrule
\end{tabular}
\end{table}

\subsection{Qualitative Results}
\label{sec:exp-qual}

\begin{figure}[htbp]
  \centering
  \input{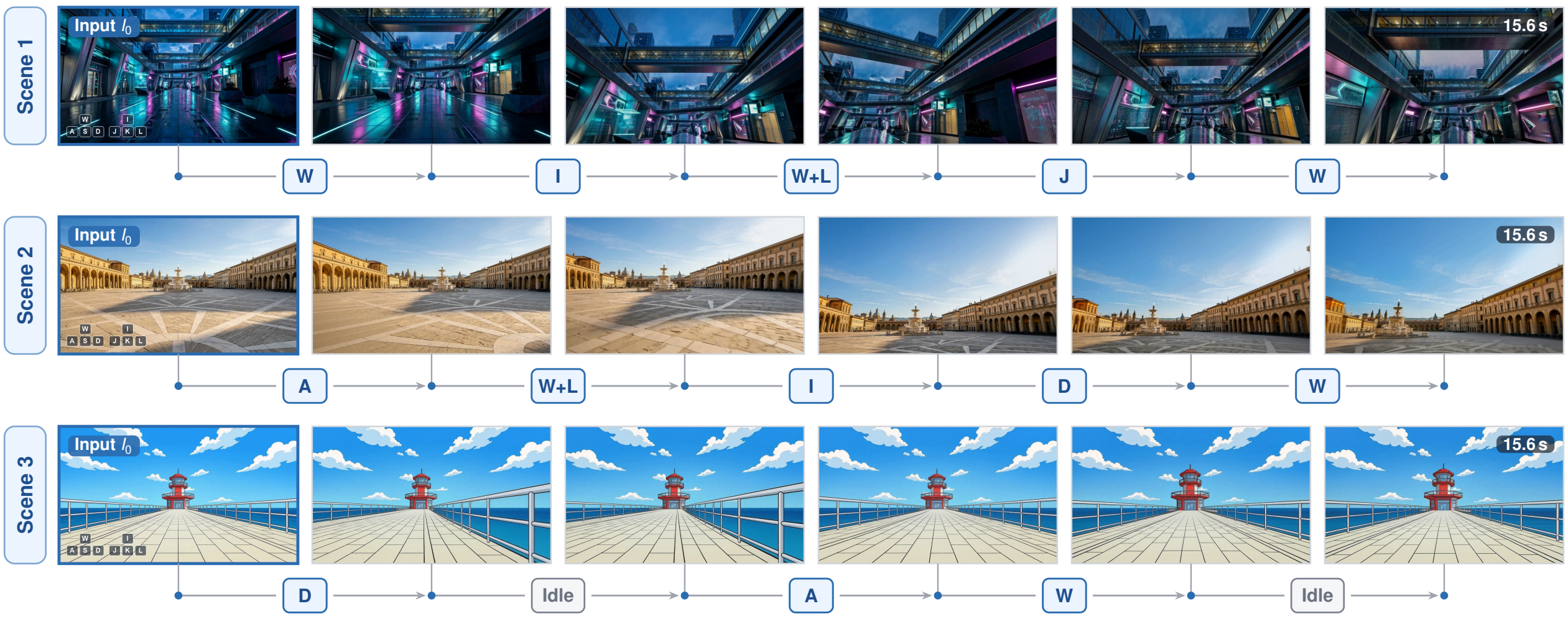}
  \caption{\textbf{Multi-action streaming examples from SemWM-FP.} Each row generates a 15.6-second video from the initial frame $I_0$ under the discrete key commands shown below.}
  \label{fig:qual-fp}
\end{figure}

\begin{figure}[htbp]
  \centering
  \input{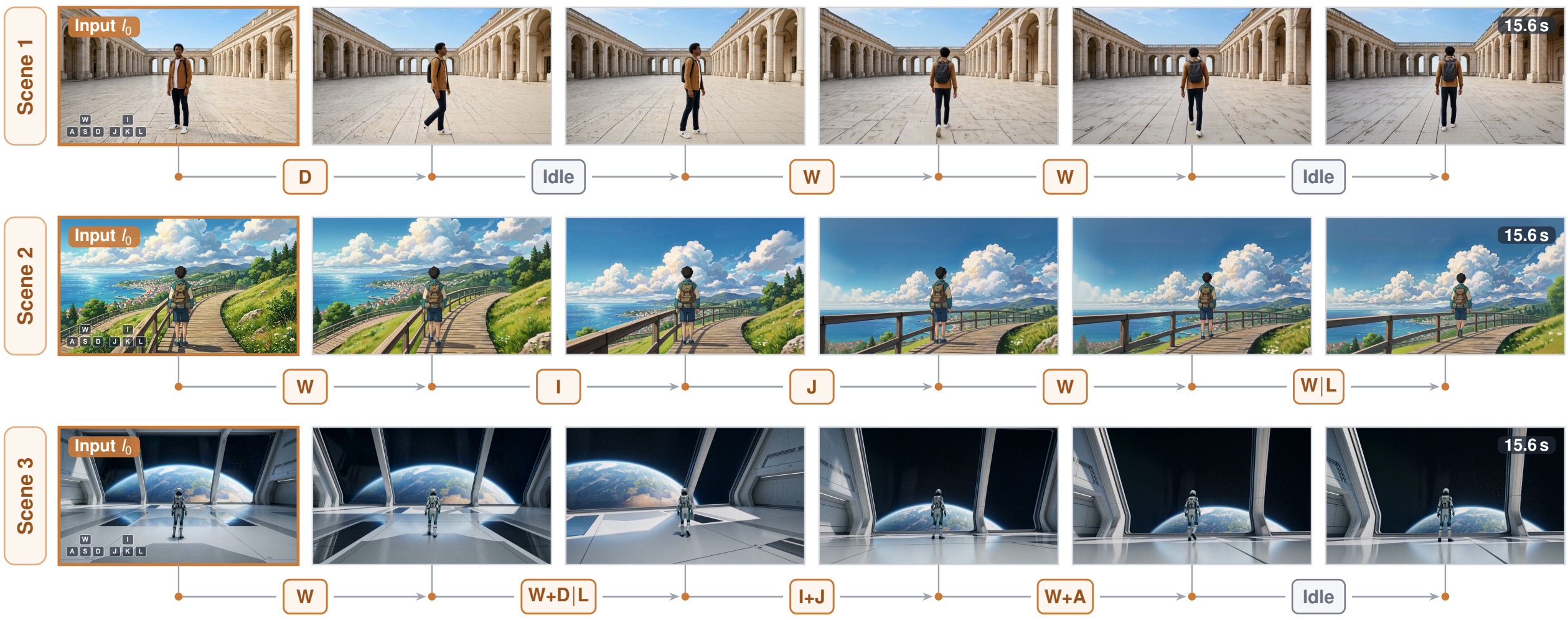}
  \caption{\textbf{Multi-action streaming examples from SemWM-TP.} Each row generates a 15.6-second video from the initial frame $I_0$ under the character and camera key commands shown below.}
  \label{fig:qual-tp}
\end{figure}

We show 15.6-second multi-action streaming rollouts from SemWM-FP in Figure~\ref{fig:qual-fp} and from SemWM-TP in Figure~\ref{fig:qual-tp}. In the first-person examples in Figure~\ref{fig:qual-fp}, SemWM-FP generalizes across diverse real-world and stylized initial images. Across consecutive translation, rotation, and composite camera commands, the model adjusts camera motion promptly at each key switch while preserving perspective, scene geometry, and visual consistency. In the third-person examples in Figure~\ref{fig:qual-tp}, SemWM-TP likewise maintains reliable interactive control across diverse scenes and visual styles. Across consecutive character-movement, camera-rotation, and decoupled composite commands, it preserves coherent character identity, limb motion, and visual style. Side-by-side visual comparisons with baseline world models under identical initial frames and key sequences are provided in Appendix~\ref{sec:appendix-qual}.

\subsection{Ablation Studies}
\label{sec:exp-ablation}

\paragraph{Semantically Initialized Learnable Action Bank.}
To examine the effects of semantic initialization and joint optimization, we conduct an ablation during the offline bidirectional training stage. All five variants are trained for 1,200 steps at 480p resolution on the same 5.6K third-person clips with identical LoRA settings. At evaluation, we run 50-step offline bidirectional sampling on the third-person test set and report the average across three random seeds in Table~\ref{tab:ablation-bank}. When the action bank is randomly initialized and trained jointly with LoRA, action accuracy reaches only 9.55\%. This confirms that under limited data, the model cannot learn discrete key-to-motion mappings from scratch. Using fixed short action prompts with LoRA training raises accuracy to 32.38\%. With the action bank initialized from full motion descriptions and kept frozen, training only LoRA raises accuracy to 55.38\%. This shows that motion-language priors in the pretrained text encoder provide the main foundation for data-efficient control. Jointly updating the action bank with attention LoRA improves accuracy to 59.55\%, while all five VBench quality metrics remain stable. Notably, swapping the jointly trained LoRA back to the un-updated initial semantic bank at inference still achieves 59.38\% accuracy. This result indicates that the regularization keeps the learned bank close to the pretrained semantic space, so joint training mainly provides a better optimization trajectory for LoRA.

\begin{table}[htbp]
\centering
\caption{\textbf{Ablation of semantic initialization and the learnable action bank.} All variants are trained in the third-person offline bidirectional stage and averaged across three random seeds. VBench abbreviations follow Table~\ref{tab:testset}.}
\label{tab:ablation-bank}
\footnotesize
\setlength{\tabcolsep}{4.5pt}
\begin{tabular}{lcccccc}
\reporttoprule
 & & \multicolumn{5}{c}{\textbf{VBench}} \\
\cmidrule(lr){3-7}
\rowcolor{LovartLight}
\textbf{Variant} & \textbf{Action Acc. $\uparrow$} & \textbf{SC $\uparrow$} & \textbf{BC $\uparrow$} & \textbf{MS $\uparrow$} & \textbf{IQ $\uparrow$} & \textbf{AQ $\uparrow$} \\
\midrule
Randomly initialized bank + LoRA & 9.55\% & 94.77\% & 96.83\% & 99.10\% & 67.22\% & 56.71\% \\
Fixed short prompts + LoRA & 32.38\% & 95.07\% & 96.41\% & 99.15\% & 65.91\% & 56.02\% \\
Frozen semantic bank + LoRA & 55.38\% & 94.85\% & 96.39\% & 99.11\% & 65.97\% & 55.93\% \\
Joint LoRA + initial bank at inference & 59.38\% & 94.19\% & 96.13\% & 99.05\% & 65.84\% & 55.74\% \\
\midrule
\reporthighlight
\textbf{Learnable semantic bank + LoRA (Ours)} & \textbf{59.55\%} & 94.20\% & 96.16\% & 99.05\% & 65.87\% & 55.71\% \\
\bottomrule
\end{tabular}
\end{table}

\paragraph{Staged Streaming Adaptation.}
To test whether the full-clip block-causal transition stage is necessary, we start from the same first-person offline bidirectional model and compare direct sliding-window training against staged streaming adaptation. Both runs use the same training data and train on the same total number of video chunks. Before distillation, Table~\ref{tab:ablation-staged} compares both models on the first-person test set under the same 20-step streaming autoregressive inference, covering multi-action control accuracy, ground-truth replay errors, and VBench visual quality. Under the same total training budget, staged streaming adaptation outperforms direct sliding-window training across all metrics. Specifically, multi-action accuracy rises by 10.06 percentage points to 77.74\%, and key-release stopping improves from 53.47\% to 84.03\%. Ground-truth replay PSNR also increases to 27.79~dB, alongside higher scores across all five VBench metrics. When switching directly to a bounded sliding window, the model faces both causal masking and history truncation at once, making it more prone to relying on prior motion inertia during long-sequence training. By contrast, a full-clip block-causal transition lets the model establish unidirectional prediction before adapting to the truncated cache. As a result, lightweight fine-tuning preserves both control accuracy and visual consistency.

\begin{table}[htbp]
\centering
\caption{\textbf{Ablation of staged streaming adaptation versus direct sliding-window training.} Both runs share the same offline initialization and training budget; metrics follow Table~\ref{tab:testset}(a).}
\label{tab:ablation-staged}
\footnotesize
\setlength{\tabcolsep}{3.5pt}
\begin{tabular}{lccccccccc}
\reporttoprule
 & \multicolumn{2}{c}{\textbf{Multi-Action}} & \multicolumn{2}{c}{\textbf{GT Replay}} & \multicolumn{5}{c}{\textbf{VBench}} \\
\cmidrule(lr){2-3}\cmidrule(lr){4-5}\cmidrule(lr){6-10}
\rowcolor{LovartLight}
\textbf{Variant} & \textbf{Acc. $\uparrow$} & \textbf{Switch / Stop $\uparrow$} & \textbf{PSNR $\uparrow$} & \textbf{RPE (m / $^\circ$) $\downarrow$} & \textbf{SC $\uparrow$} & \textbf{BC $\uparrow$} & \textbf{MS $\uparrow$} & \textbf{IQ $\uparrow$} & \textbf{AQ $\uparrow$} \\
\midrule
Direct sliding-window training & 67.68\% & 78.24\% / 53.47\% & 27.57 & 0.593 / 4.49 & 88.22\% & 93.26\% & 98.87\% & 51.20\% & 48.52\% \\
\midrule
\reporthighlight
\textbf{Staged streaming adaptation (Ours)} & \textbf{77.74\%} & \textbf{78.70\% / 84.03\%} & \textbf{27.79} & \textbf{0.586 / 4.45} & \textbf{90.12\%} & \textbf{94.10\%} & \textbf{99.07\%} & \textbf{53.27\%} & \textbf{49.67\%} \\
\bottomrule
\end{tabular}
\end{table}

\section{Conclusion}
\label{sec:conclusion}

We presented SemWM, a four-step interactive streaming world model built on MiniMax-H3 under a small data budget. By reusing the text-following prior of the pretrained video backbone, we parameterize discrete keys as a semantically initialized learnable action bank and optimize it jointly with attention LoRA, avoiding a separate action encoder trained from scratch. Before online causal consistency distillation and autoregressive distribution matching distillation, we introduce full-clip block-wise causal attention and the sliding-window KV cache with a first-chunk attention sink in separate stages. This staged transition preserves offline key-following behavior under lightweight fine-tuning.

With this unified pipeline, we train first-person and third-person four-step interactive streaming world models using approximately 10K action-labeled clips. Experiments show that semantic initialization and joint optimization establish reliable key control while preserving native visual quality under limited data. Across action-control and VBench evaluations on held-out test sets, SemWM achieves accurate key following, responsive action switching, and stable visual continuity at four denoising steps per chunk. Overall, these results validate that pretrained video backbones can be effectively adapted for interactive streaming generation under compact data and LoRA budgets.

\phantomsection
\addcontentsline{toc}{section}{References}
\bibliographystyle{unsrtnat}
\bibliography{references}

\clearpage
\appendix
\section{Additional Qualitative Comparisons}
\label{sec:appendix-qual}

\subsection{First-Person Multi-Model Comparisons}
\label{sec:appendix-fp}

Figure~\ref{fig:app-fp} compares SemWM-FP with 50-step offline MiniMax-H3~\citep{minimax2026h3}, Matrix-Game~2.0~\citep{he2025matrixgame2}, Matrix-Game~3.0~\citep{wang2026matrixgame3}, and Yume~1.5~\citep{mao2025yume15} under identical initial frames $I_0$ and 15.6-second key sequences, with each model evaluated at its native resolution. Across diverse scenes, SemWM-FP accurately follows consecutive key commands at four denoising steps per chunk while maintaining coherent perspective and scene structure.

\begin{figure}[htbp]
  \centering
  \captionsetup{aboveskip=4pt,belowskip=0pt}
  \includegraphics[width=0.95\linewidth]{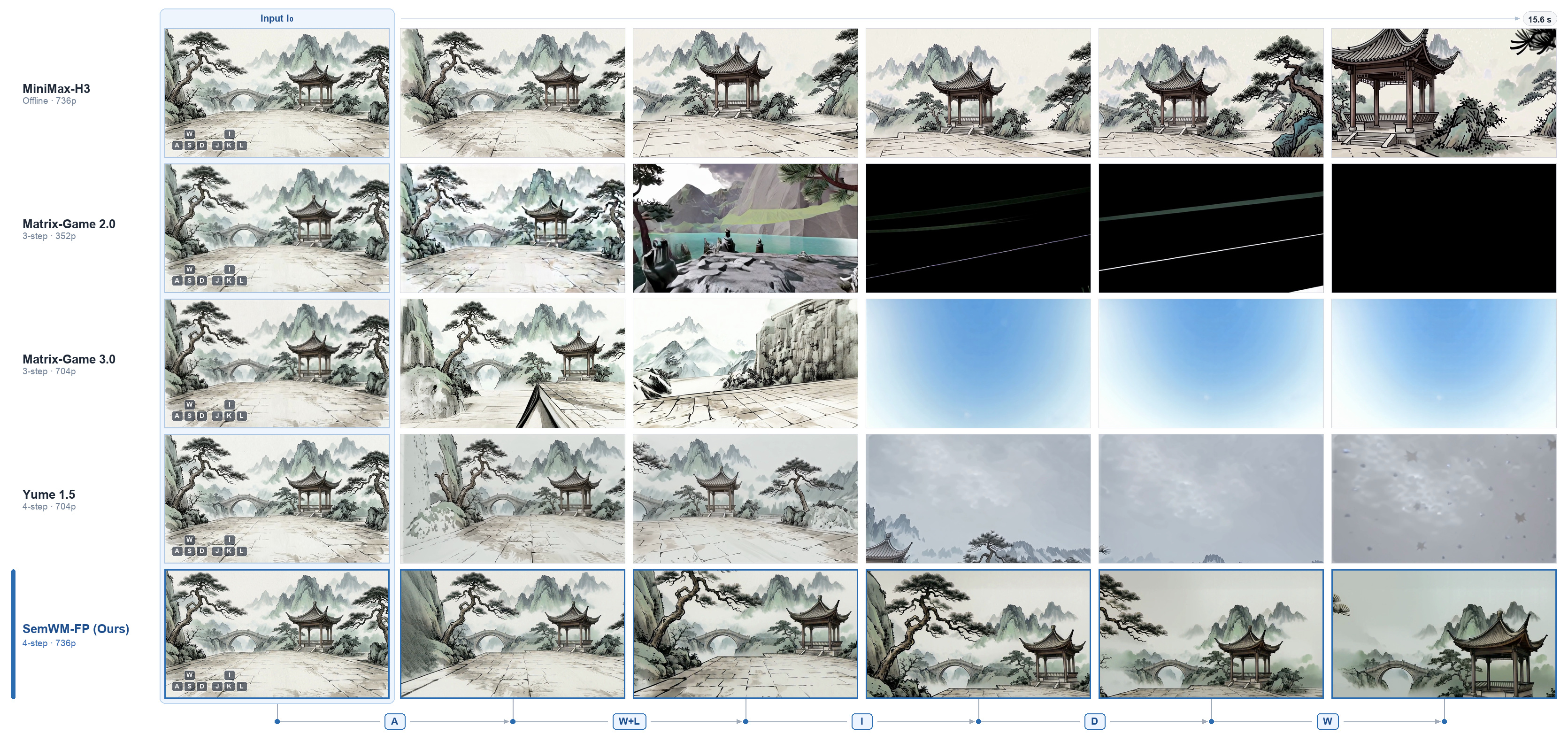}\\[6pt]
  \includegraphics[width=0.95\linewidth]{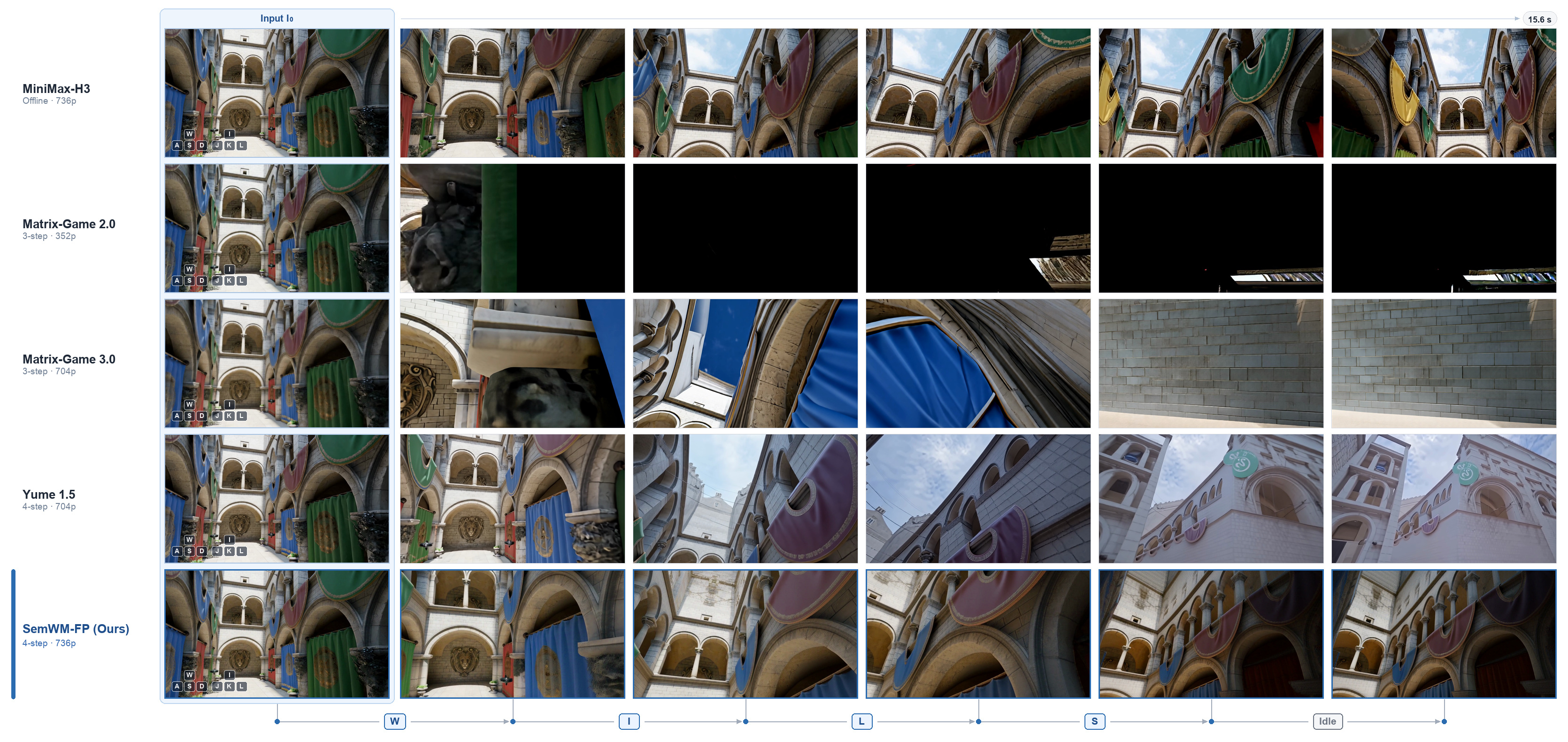}
  \caption{\textbf{First-person multi-model qualitative comparisons.} All models generate 15.6-second videos from the same initial frame $I_0$ under the key sequence shown below each group.}
  \label{fig:app-fp}
\end{figure}

\begin{figure}[t]
  \ContinuedFloat
  \centering
  \captionsetup{aboveskip=4pt,belowskip=0pt}
  \includegraphics[width=0.90\linewidth]{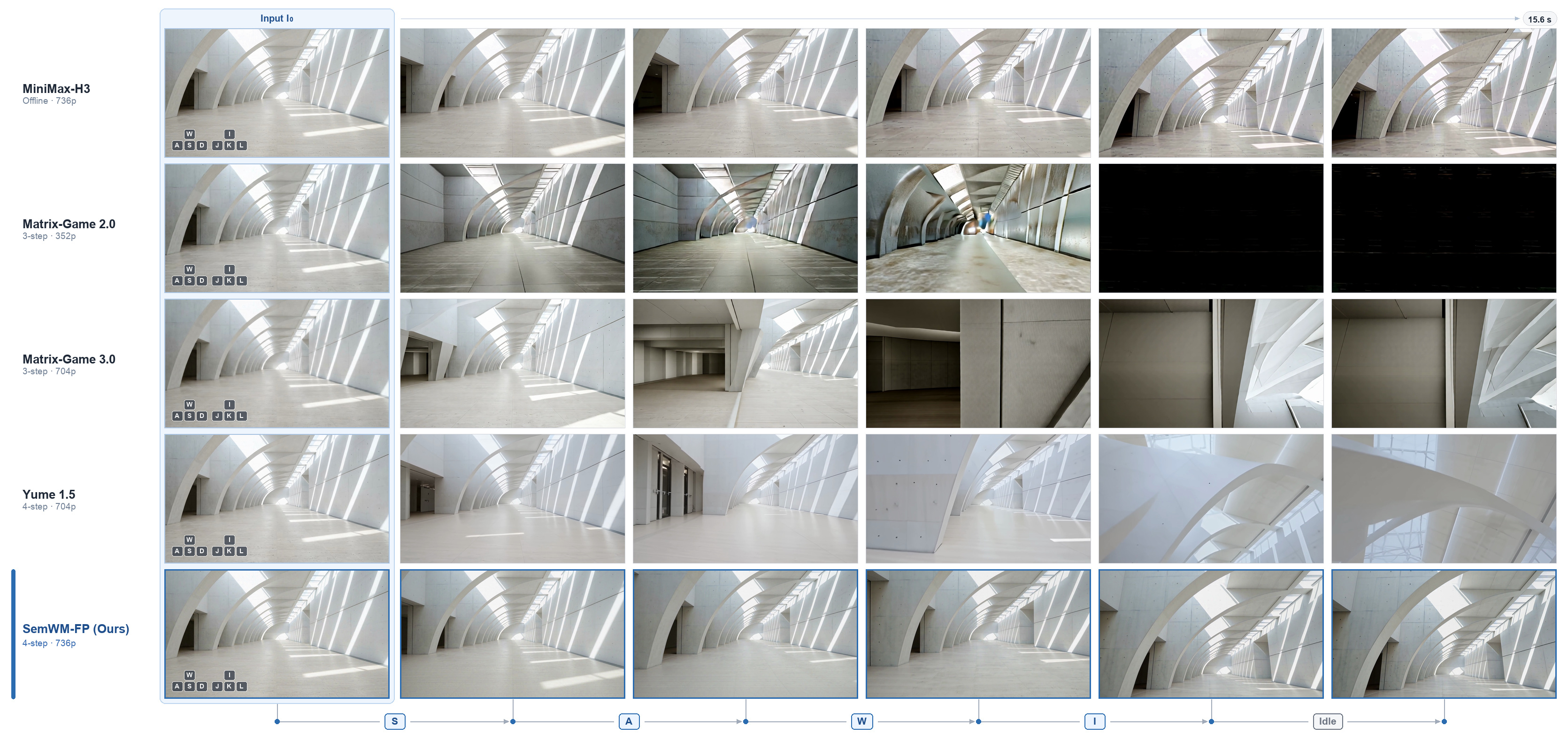}\\[4pt]
  \includegraphics[width=0.90\linewidth]{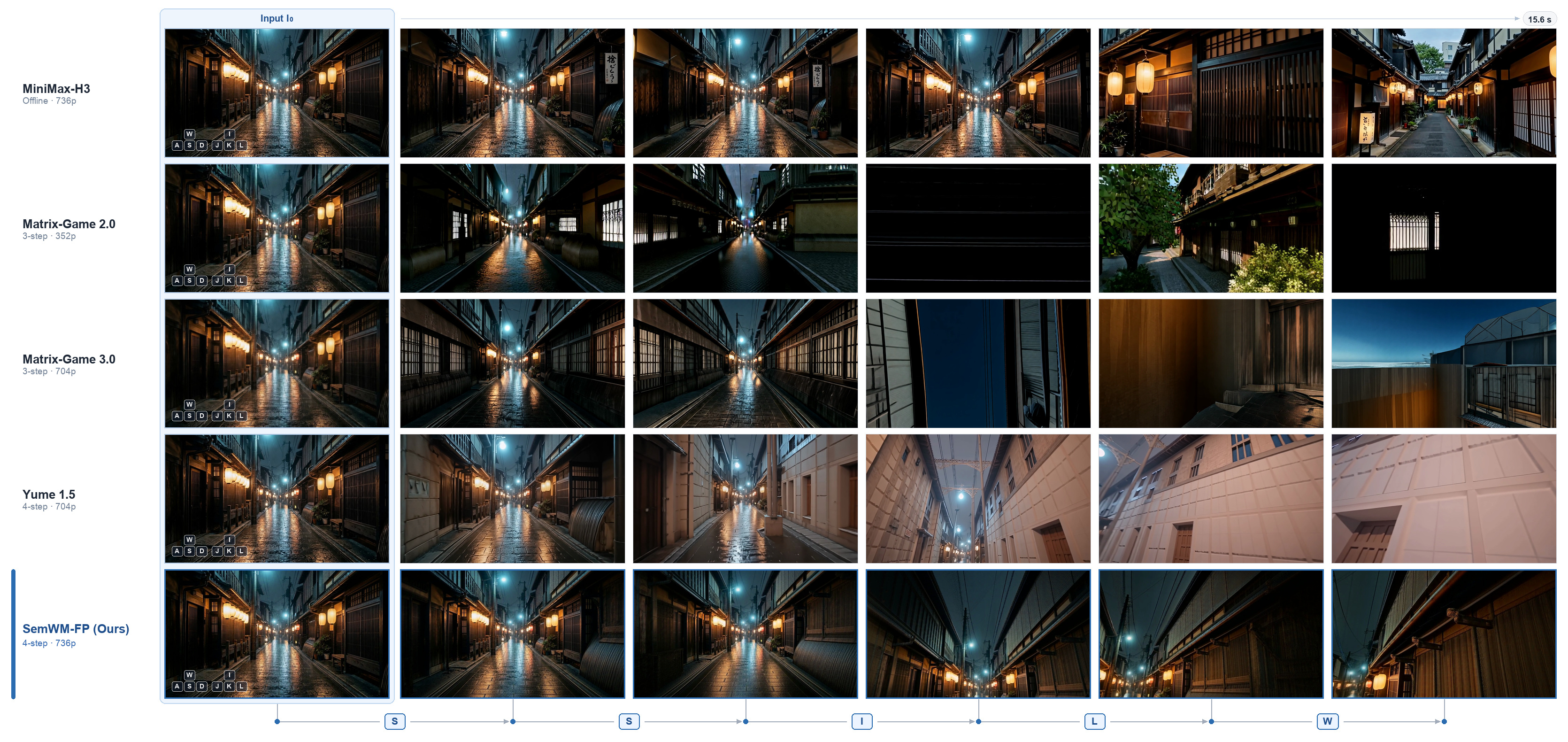}\\[4pt]
  \includegraphics[width=0.90\linewidth]{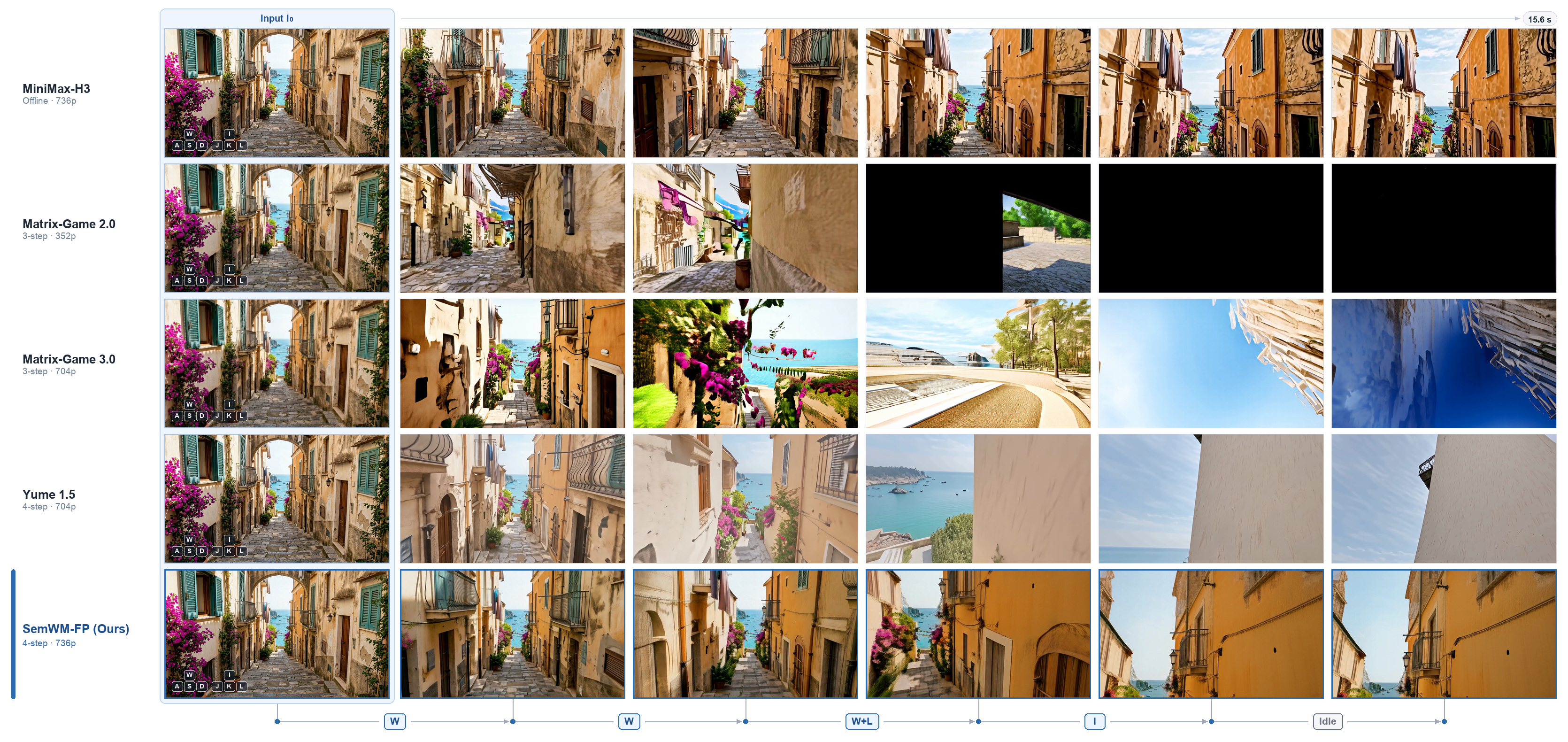}
  \caption{\textbf{First-person multi-model qualitative comparisons} (continued).}
\end{figure}

\clearpage
\subsection{Third-Person Multi-Model Comparisons}
\label{sec:appendix-tp}

Figure~\ref{fig:app-tp} compares SemWM-TP with 50-step offline MiniMax-H3~\citep{minimax2026h3}, H3-World~\citep{h3world2026}, and ABot-World~\citep{jiang2026abot} under identical initial frames $I_0$ and 15.6-second key sequences, with each model evaluated at its native resolution. Across diverse scenes, SemWM-TP accurately follows consecutive character and camera key commands at four denoising steps per chunk while preserving character identity and visual style.

\begin{figure}[htbp]
  \centering
  \captionsetup{aboveskip=4pt,belowskip=0pt}
  \includegraphics[width=0.94\linewidth]{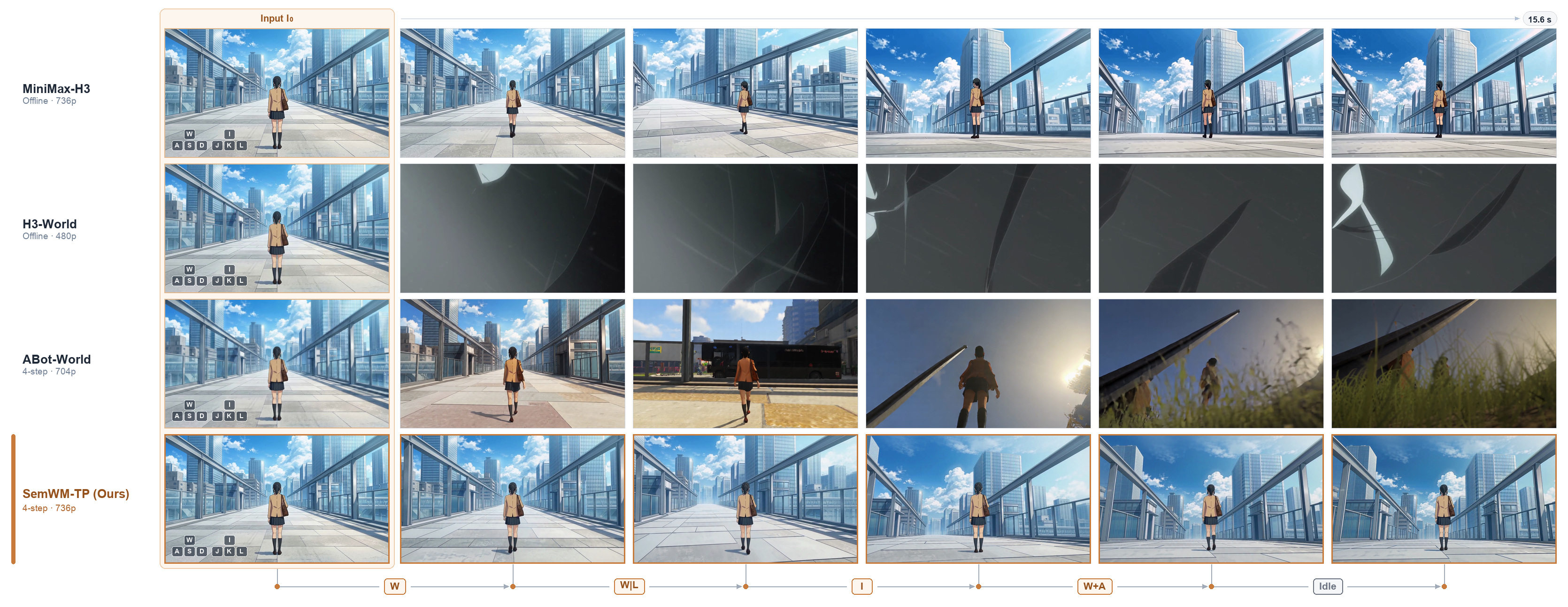}\\[5pt]
  \includegraphics[width=0.94\linewidth]{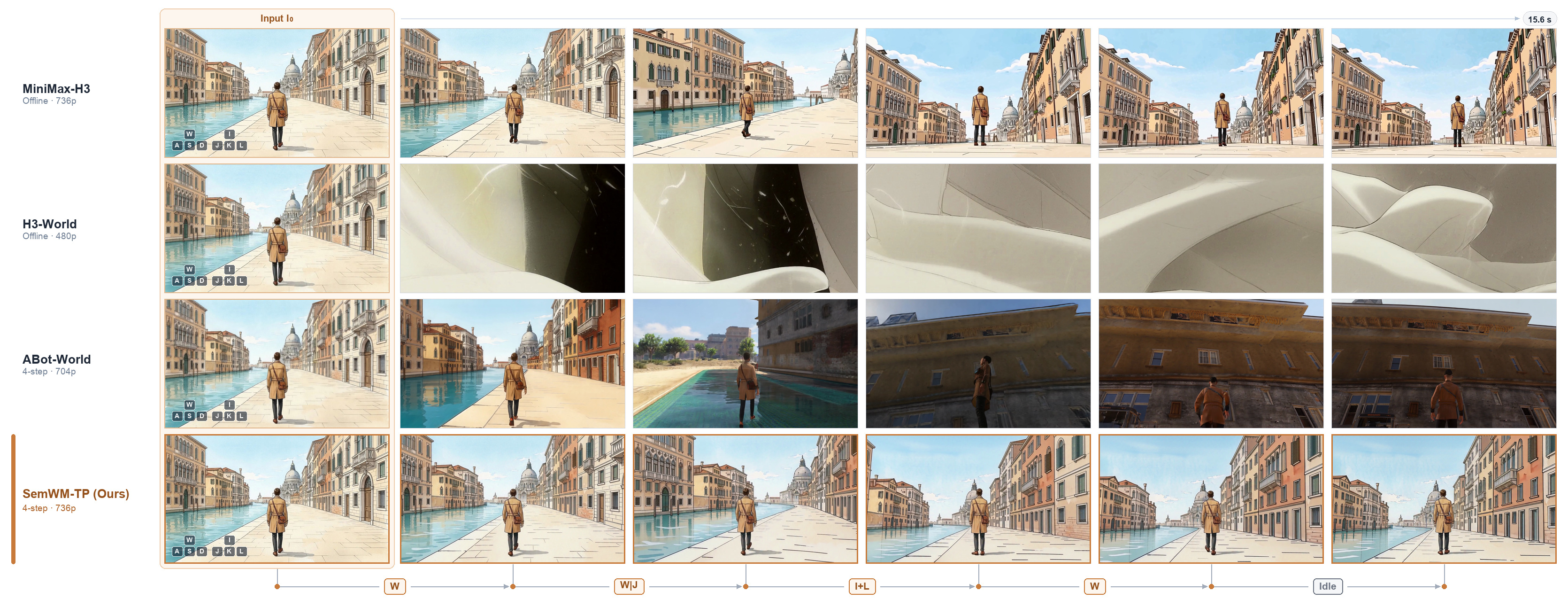}\\[5pt]
  \includegraphics[width=0.94\linewidth]{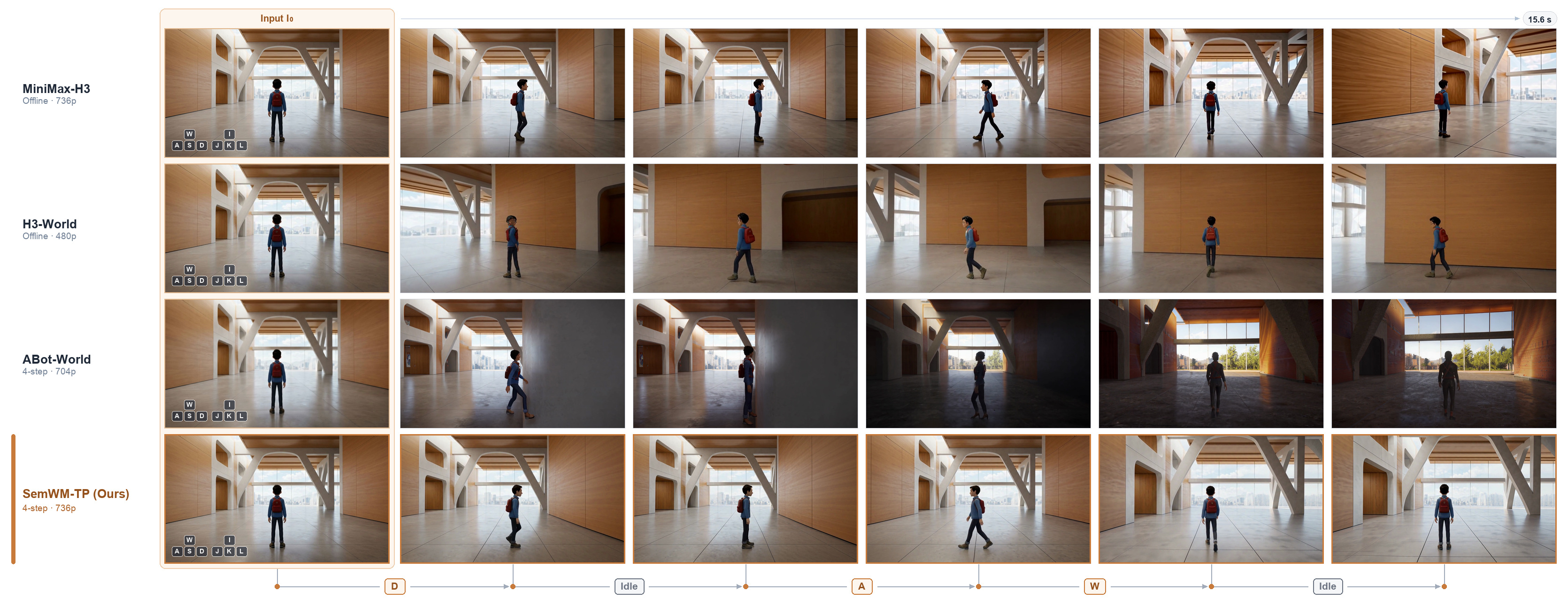}
  \caption{\textbf{Third-person multi-model qualitative comparisons.} All models generate 15.6-second videos from the same initial frame $I_0$ under the key sequence shown below each group.}
  \label{fig:app-tp}
\end{figure}

\begin{figure}[t]
  \ContinuedFloat
  \centering
  \captionsetup{aboveskip=4pt,belowskip=0pt}
  \includegraphics[width=0.95\linewidth]{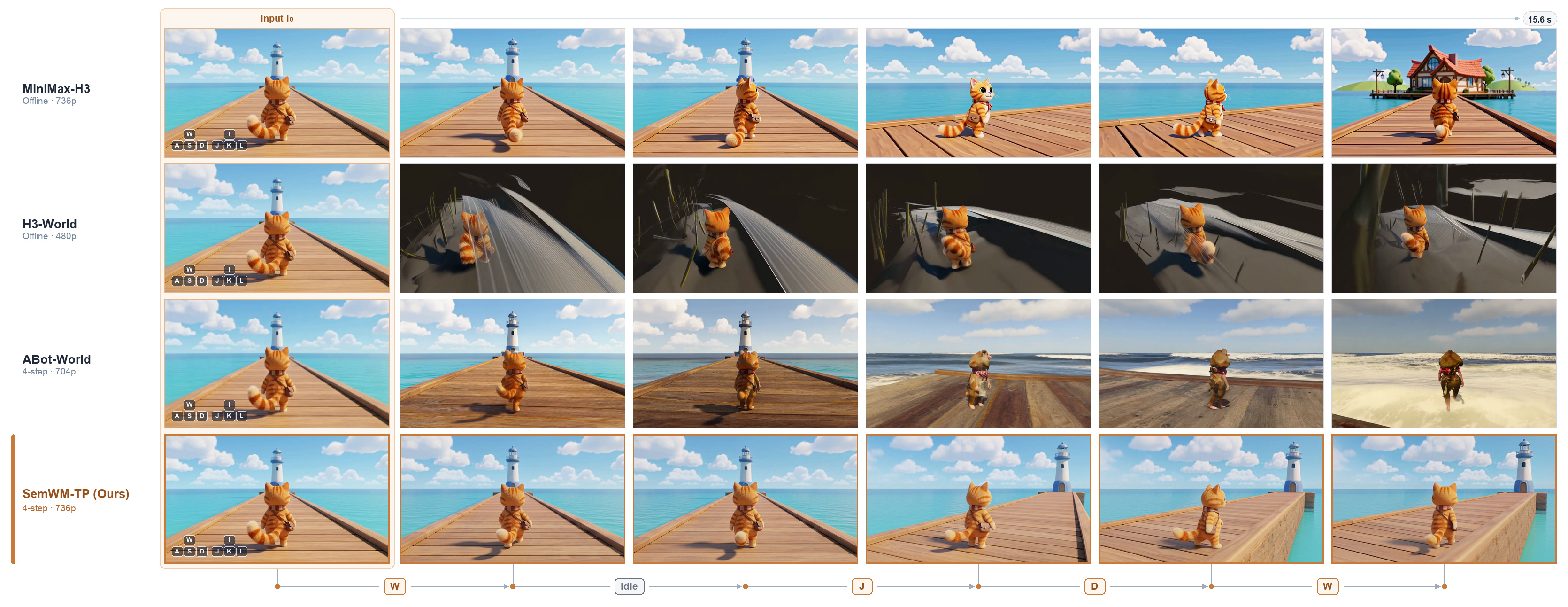}\\[6pt]
  \includegraphics[width=0.95\linewidth]{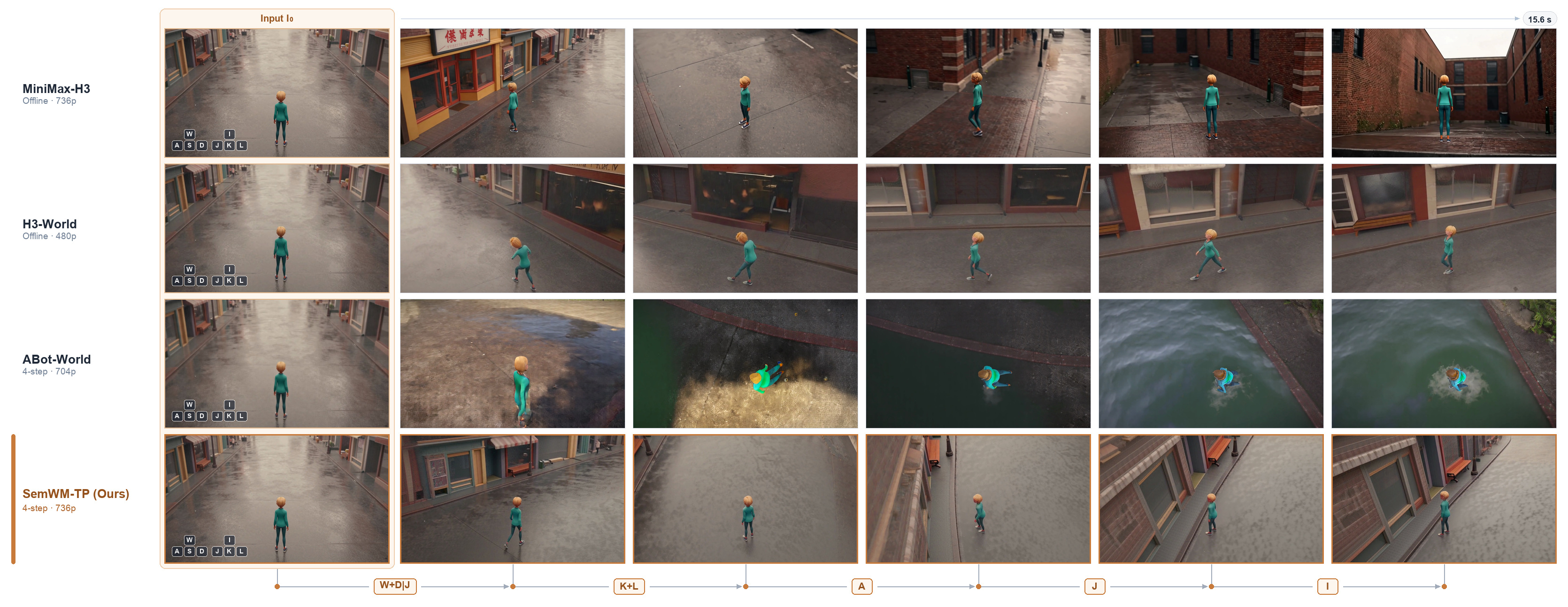}
  \caption{\textbf{Third-person multi-model qualitative comparisons} (continued).}
\end{figure}

\clearpage
\section{Public Benchmark Evaluation on WBench}
\label{sec:appendix-wbench}

We additionally evaluate SemWM-FP and SemWM-TP on the navigation subset of WBench~\citep{wbench2026}, which spans 8.5-to-25.5-second multi-turn rollouts, against open-source discrete-action world models on the official leaderboard. Because the closed-source Doubao-Seed-2.0-lite API endpoint used on the official leaderboard is no longer accessible and scores from different VLM judges are not directly comparable, Table~\ref{tab:wbench} compares the three dimensions that do not involve a VLM judge: Video Quality, Interaction, and Consistency. On the remaining VLM-judged dimensions evaluated locally with the official Qwen3.8-27B judge, SemWM-FP scores 67.7 on Setting and 53.4 on Physical with a five-dimension average of 73.3, while SemWM-TP scores 68.5 on Setting and 53.7 on Physical with a five-dimension average of 72.7.

\begin{table}[htbp]
\centering
\caption{\textbf{Comparison with open-source discrete-action world models on the WBench navigation subset.} We report the three dimensions that do not involve a VLM judge. Each model is evaluated at its native resolution, and data scale follows each paper's reported unit. Best results in each column are in \textbf{bold} and second-best are \underline{underlined}.}
\label{tab:wbench}
\footnotesize
\setlength{\tabcolsep}{6.5pt}
\begin{tabular}{lccccc}
\reporttoprule
\rowcolor{LovartLight}
\textbf{Model} & \textbf{Res.} & \textbf{Quality $\uparrow$} & \textbf{Interaction $\uparrow$} & \textbf{Consistency $\uparrow$} & \textbf{Data Scale} \\
\midrule
HY-GameCraft (2025)~\citep{li2025gamecraft} & 720p & 73.0 & 66.3 & 72.6 & $>$1M clips \\
Matrix-Game 2.0 (2025)~\citep{he2025matrixgame2} & 352p & 73.8 & 80.3 & 65.1 & $\sim$1.2M clips \\
Matrix-Game 3.0 (2026)~\citep{wang2026matrixgame3} & 720p & 75.5 & \underline{83.6} & 74.5 & -- \\
Infinite-World (2026)~\citep{wu2026infiniteworld} & 480p & 77.0 & 75.4 & 80.0 & -- \\
ABot-World (2026)~\citep{jiang2026abot} & 720p & 76.8 & \textbf{84.0} & 79.5 & $\ge$500 h \\
\midrule
\reporthighlight
\textbf{SemWM-TP (Ours)} & 720p & \underline{77.1} & 76.0 & \textbf{88.4} & $\sim$10K clips \\
\reporthighlight
\textbf{SemWM-FP (Ours)} & 720p & \textbf{78.5} & 81.8 & \underline{85.4} & $\sim$12K clips \\
\bottomrule
\end{tabular}
\end{table}

\section{Limitations and Future Work}
\label{sec:appendix-limitations}

Based on our benchmark and test-set evaluations, SemWM still has three main limitations that point to future directions:
\begin{itemize}
  \item \textbf{Open-Ended Text Events and Physical Interactions.} At inference, SemWM takes only the initial frame and discrete keys without free-form text event prompts. Future work can combine the semantic action bank with open-ended language instructions to support event-triggered dynamics and richer physical interactions.
  \item \textbf{Control Precision and Continuous Camera Trajectories.} Discrete key interfaces cannot express arbitrary motion magnitudes or continuous velocity changes. A natural next step is to extend this data-efficient semantic prior to continuous camera-trajectory control, supporting finer viewpoint manipulation under low data and parameter budgets.
  \item \textbf{Long-Horizon Consistency and Spatial Memory.} The fixed-size sliding-window KV cache keeps memory and latency constant, but provides only bounded temporal context. Over extended rollouts or viewpoint revisits, this can still introduce gradual appearance or compositional drift. Incorporating lightweight memory retrieval or history compression, together with larger-scale long-sequence training, is a promising direction to further improve long-horizon consistency.
\end{itemize}

\end{document}